\pdfoutput=1
\documentclass{article}
\usepackage{microtype}
\usepackage{graphicx}
\usepackage{booktabs}
\usepackage{multirow}
\usepackage{xcolor}
\usepackage{colortbl}
\usepackage{float}
\usepackage{hyperref}
\usepackage{pifont}
\newcommand{\cmark}{\ding{51}}
\newcommand{\xmark}{\ding{55}}
\usepackage{pgfplots}
\usepgfplotslibrary{groupplots}
\pgfplotsset{compat=1.17}

\ifdefined\ETFANON
\usepackage{icml2027}
\else
\usepackage[preprint]{icml2027}
\fi

\usepackage{amsmath}
\usepackage{amssymb}
\usepackage{mathtools}
\usepackage{amsthm}
\usepackage[capitalize,noabbrev]{cleveref}

\theoremstyle{definition}

\newtheorem{proposition}{Proposition}

\newcommand{\ETf}{ET$^5$}
\newcommand{\Tf}{T$^5$}
\newcommand{\Tfp}{T$^{5+}$}
\newcommand{\ETfp}{ET$^{5+}$}

\newcommand{\RANDS}{0.10}\newcommand{\RANDSP}{56.05}\newcommand{\RANDB}{0.10}\newcommand{\RANDBP}{67.57}
\definecolor{oursbg}{RGB}{219,225,255}%
\colorlet{oursbgB}{oursbg}%
\definecolor{teacherbg}{RGB}{255,222,202}%
\definecolor{groupbg}{RGB}{239,239,239}%

\usepackage{algorithm}
\usepackage{algorithmic}
\usepackage{placeins}

\icmltitlerunning{ET\smash{$^5$}: Efficient Initialization for Linearizing Vision Transformers with TTT}

\begin{document}

\twocolumn[
  \icmltitle{\raisebox{-0.32\height}{\includegraphics[height=1.45em]{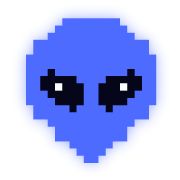}}\hspace{0.3em}ET$^5$: Efficient Initialization for Linearizing\\Vision Transformers with Test-Time Training}

  \icmlsetsymbol{equal}{*}
  \begin{icmlauthorlist}
    \icmlauthor{Guangfu Guo}{equal,clemson,claim}
    \icmlauthor{Xiaoqian Lu}{equal,uottawa}
    \icmlauthor{Linsey Pang}{paypal}
    \icmlauthor{Weiran Yao}{actava}
    \icmlauthor{Haolin Chen}{actava}
    \icmlauthor{Long Cheng}{clemson}
    \icmlauthor{Kunpeng Liu}{clemson,claim}
  \end{icmlauthorlist}
  \icmlaffiliation{clemson}{Clemson University}
  \icmlaffiliation{uottawa}{University of Ottawa}
  \icmlaffiliation{paypal}{PayPal}
  \icmlaffiliation{actava}{actAVA AI}
  \icmlaffiliation{claim}{CLAIM Lab}
  \icmlcorrespondingauthor{Long Cheng}{lcheng2@clemson.edu}
  \icmlcorrespondingauthor{Kunpeng Liu}{kunpenl@clemson.edu}
  \icmlkeywords{Test-Time Training, Linear Attention, Model Conversion, Initialization, Architecture Evaluation}
  \vskip 0.3in
]

\printAffiliationsAndNotice{\icmlEqualContribution}

\ifdefined\ETFANON\else
\hypersetup{%
  pdftitle={ET5: Efficient Initialization for Linearizing Vision Transformers with Test-Time Training},
  pdfauthor={Guangfu Guo, Xiaoqian Lu, Linsey Pang, Weiran Yao, Haolin Chen, Long Cheng, Kunpeng Liu},
  pdfsubject={Machine Learning},
  pdfkeywords={test-time training, linear attention, model conversion, initialization, vision transformers}}
\fi

\begin{abstract}
Converting pretrained Vision Transformers to Test-Time Training (TTT) models allows the pretrained weights to be reused, but the randomly initialized TTT parameters require substantial fine-tuning.
The initialization of a TTT layer determines how its inner model adapts to each input sequence, and we show that certain initializations of a Swish-gated linear unit (SwiGLU) inner model restrict this adaptation.
We introduce \ETf{}, which matches the post-update output of each TTT layer to the pretrained softmax attention.
\ETf{} differentiates through the inner update and fits layers independently on cached teacher activations.
Without end-to-end fine-tuning, converted DeiT models with neighborhood attention stay within one percentage point of their teachers on ImageNet-1K.
On Stable Diffusion 3.5, \ETf{} recovers the teacher's DPG-Bench score in 2.3 H100 GPU-hours, and with 800 low-rank adaptation (LoRA) steps it surpasses the fully fine-tuned \Tf{} conversion using 8.7 instead of 24.6 GPU-hours.
\ETf{} also recovers the architecture choices of \Tf{} at about 0.5\% of the training cost per candidate.
\end{abstract}

\begin{figure}[t]
\centering
\includegraphics[width=\columnwidth]{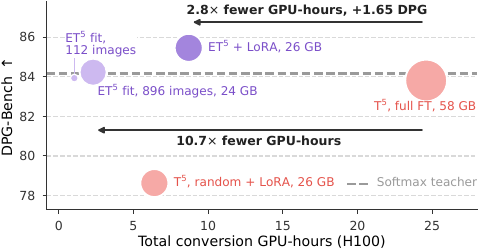}
\vskip -0.05in
\caption{Conversion cost of Stable Diffusion 3.5 to TTT. DPG-Bench scores versus total conversion GPU-hours on H100 GPUs. Marker area represents the peak GPU memory of each conversion run. The two \ETf{} calibration runs use 112 and 896 images, respectively; the 112-image run is drawn as a small marker. The dashed line denotes the pretrained softmax teacher.}
\label{fig:cost}
\end{figure}

\begin{figure*}[t]
\centering
\begin{minipage}[c]{.398\linewidth}
\includegraphics[width=\linewidth]{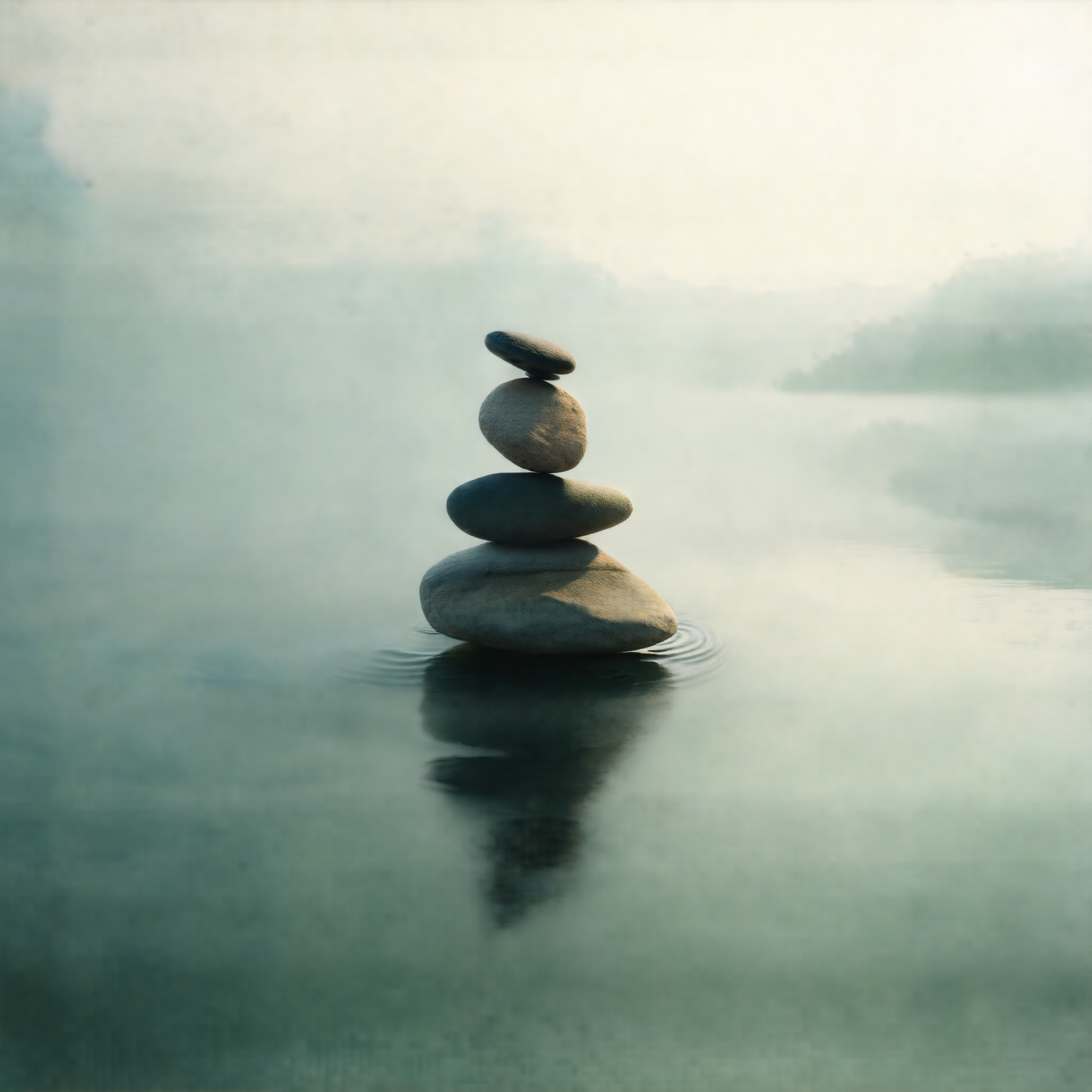}
\end{minipage}\hfill
\begin{minipage}[c]{.598\linewidth}
\includegraphics[width=.33\linewidth]{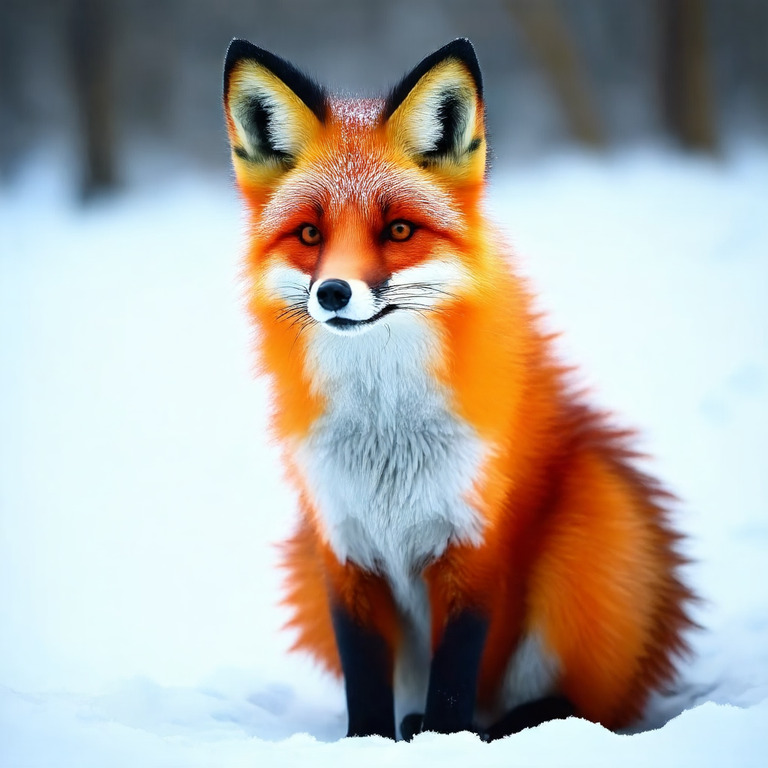}\hfill
\includegraphics[width=.33\linewidth]{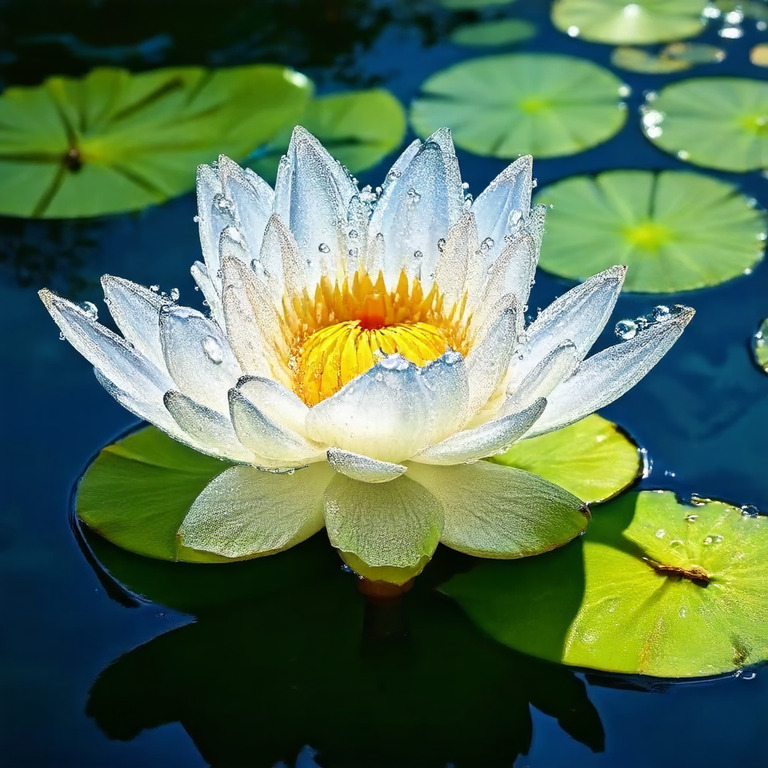}\hfill
\includegraphics[width=.33\linewidth]{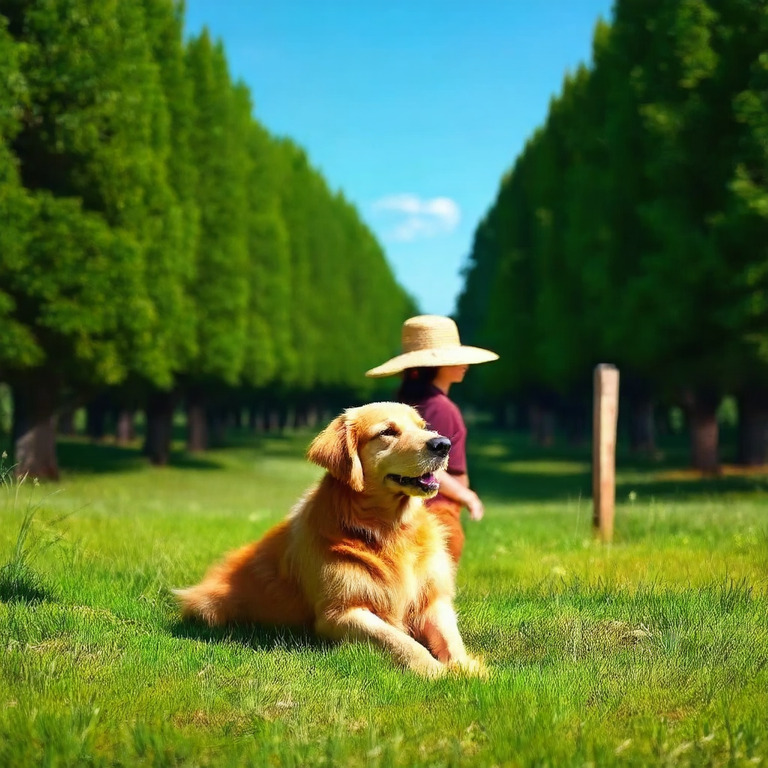}\par\vspace{1pt}
\includegraphics[width=.33\linewidth]{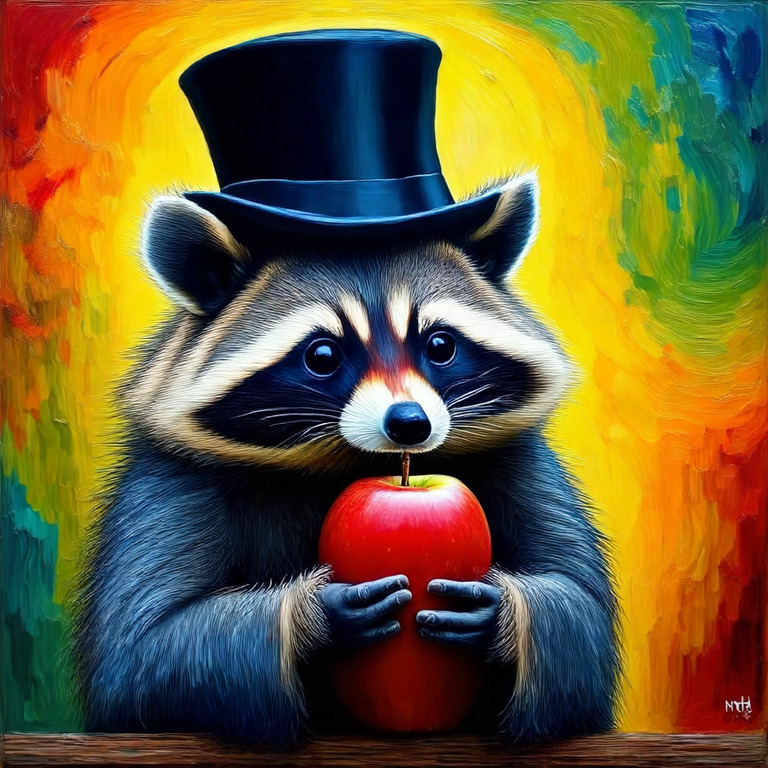}\hfill
\includegraphics[width=.33\linewidth]{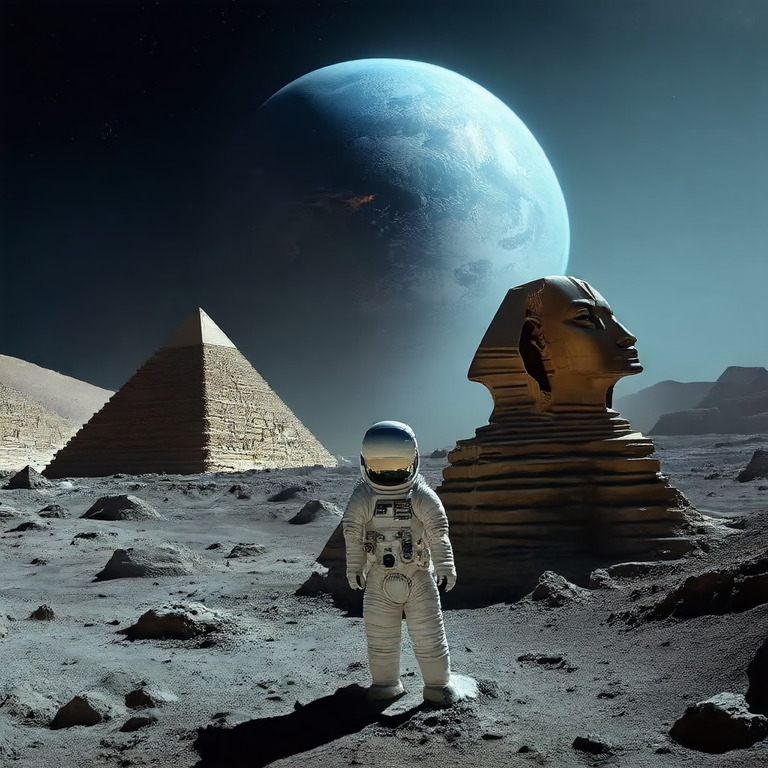}\hfill
\includegraphics[width=.33\linewidth]{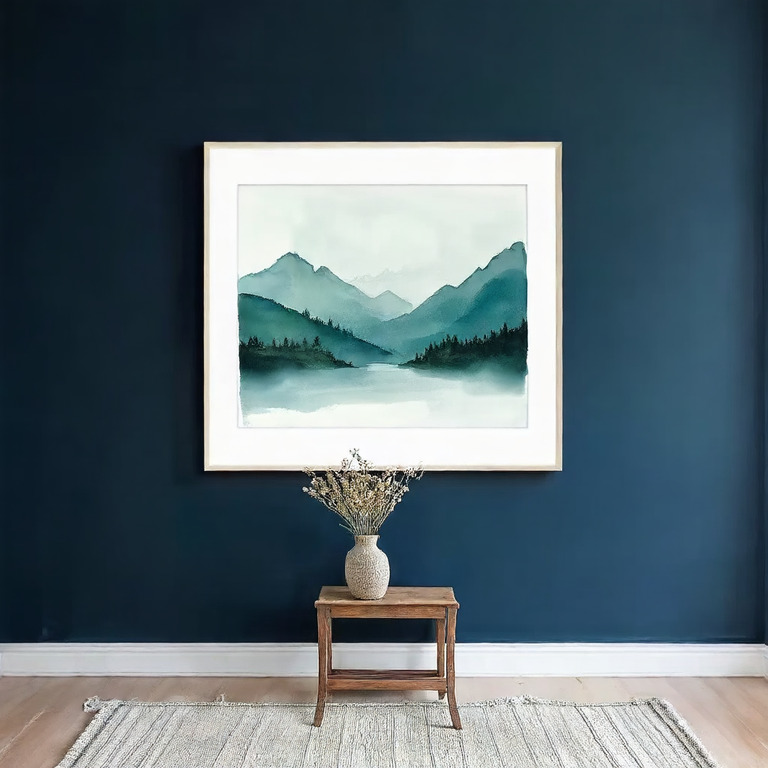}
\end{minipage}
\vskip -0.05in
\caption{High-resolution generation with the converted SD3.5 model. Samples from SD3.5-\Tf{} initialized with \ETf{} and adapted with 800 LoRA steps, at $2048{\times}2048$ (left) and $1024{\times}1024$ (right).}
\label{fig:teaser}
\end{figure*}

\section{Introduction}
\label{sec:intro}

The cost of softmax attention grows quadratically with the number of tokens, which becomes expensive as image resolution grows.
Linear-complexity alternatives such as linear attention~\cite{linear_transformers,performer}, state-space models~\cite{mamba2,gdn} and TTT~\cite{sun2024ttt,vit3} avoid this cost, but training them from scratch discards the investment in pretrained Vision Transformers~\cite{vit,deit,dit,esser2024scaling}.
Conversion methods instead reuse the pretrained weights and replace softmax attention with a more efficient token mixer~\cite{lit,grafting,clear}.

\Tf{}~\cite{t5paper} establishes a direct correspondence between softmax attention and TTT, allowing the converted model to inherit the pretrained weights.
The new inner-model and convolution parameters are randomly initialized, however, and recovering the pretrained performance requires fine-tuning.

A TTT layer exchanges information among tokens by updating the parameters of its inner model on the input sequence.
Its initialization therefore determines not only the function of the layer at the start, but also how the layer adapts during this update.
An analytical initialization can approximate attention while restricting the subsequent inner update.
In a TTT layer with a SwiGLU inner model, setting $W_3=0$ yields a linear-attention form, but the inner gradients of $W_1$ and $W_2$ vanish, so the update changes only $W_3$.
On ImageNet-1K, such an initialization leads random initialization by 24.4 points before fine-tuning but by less than 0.5 points after one epoch of LoRA.

\begin{figure*}[t]
\centering
\includegraphics[width=\textwidth]{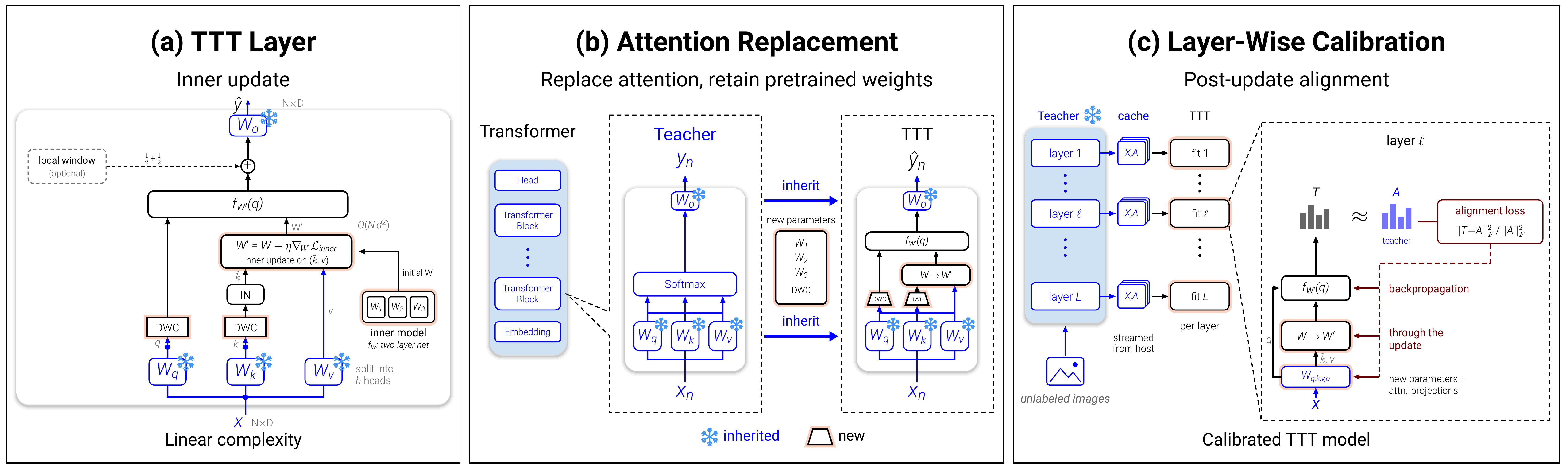}
\vskip -0.05in
\caption{Layer-wise initialization of TTT. (a) A TTT layer updates its inner model on the keys and values before evaluating it at the queries. (b) Softmax attention is replaced with TTT, retaining the pretrained projections. (c) \ETf{} fits each TTT layer to the teacher's attention output by differentiating through the inner update. Teacher inputs and outputs are cached in host memory and streamed during calibration.}
\label{fig:method}
\vskip -0.1in
\end{figure*}

We introduce \ETf{}, a layer-wise initialization method for converting pretrained Transformers to TTT (\cref{fig:method}).
\ETf{} matches the output of each TTT layer after its inner update to the output of the pretrained softmax attention, and differentiates through the update, so that it optimizes both the initial parameters and the adaptation they induce.
It fits the new TTT parameters together with the inherited attention projections on a small set of unlabeled images.
Because each layer receives the teacher's activations, the layers can be fitted independently, and streaming the cached activations from host memory keeps only the current layer on the graphics processing unit (GPU).

We find that the first-order and exact gradients of this fit agree at random initialization but separate as calibration converges, so the fit has to differentiate through the inner update rather than detach it.
Without any fine-tuning, \ETf{} brings converted DeiT models close to their teachers on ImageNet-1K, and the same procedure applies to self-supervised and vision--language backbones, semantic segmentation and class-conditional diffusion.
On Stable Diffusion 3.5 Medium (SD3.5), 2.3 GPU-hours of calibration recover the DPG-Bench score of the teacher, and 800 steps of LoRA~\cite{lora} surpass the full fine-tuning of \Tf{} with 2.8$\times$ fewer GPU-hours (\cref{fig:cost,fig:teaser}).
The calibrated models also rank TTT architectures in agreement with their 30-epoch results without end-to-end training of each candidate.

Our main contributions are summarized as follows:
\vspace{-9pt}
\begin{itemize}
\setlength{\itemsep}{1pt}\setlength{\parskip}{0pt}\setlength{\topsep}{2pt}
\item We show that certain analytical initializations of TTT layers restrict the inner update, so their advantage largely vanishes after fine-tuning.
\item We propose \ETf{}, which matches the post-update output of each TTT layer to softmax attention and differentiates through the inner update.
\item We show that \ETf{} converts pretrained models efficiently without end-to-end training and evaluates TTT architectures at low cost.
\end{itemize}
\vspace{-2pt}

\section{Related Work}
\label{sec:related}

\paragraph{Efficient Vision Transformers.}
Efficient alternatives to softmax attention include local windows~\cite{swin,natten,guo2026rangeswa}, kernel-based linear attention~\cite{linear_transformers,performer,flatten,hedgehog}, and recurrent or state-space models~\cite{gla,mamba2,deltanet,gdn,guo2026deltaflow}, adapted to recognition~\cite{vim,vmamba,guo2026visual} and diffusion~\cite{dig,linfusion,sana}.
TTT~\cite{sun2020ttt,sun2024ttt} stores the context in an inner model updated on the current sequence~\cite{behrouz2024titans,zhang2026lact,dalal2025oneminute}, linking linear attention to fast weights~\cite{schlag2021fwp} and online regression~\cite{wang2025ttregression}, and ViT$^3$~\cite{vit3} studies its design for vision.

\paragraph{Softmax-to-Linear Conversion.}
Pretrained language models are converted into recurrent or state-space models by fine-tuning~\cite{kasai2021t2r,mercat2024linearizing}, by matching teacher attention~\cite{hedgehog,lolcats}, or by distillation~\cite{mohawk,wang2024mamballama,goldstein2025radlads,raje2026opal}.
For vision, LiT~\cite{lit}, Diffusion Grafting~\cite{grafting} and CLEAR~\cite{clear} convert diffusion Transformers, ET~\cite{guo2026et} converts softmax into hybrid attention without gradients, and ViT-AdaLA~\cite{li2026vitadala}, DiD~\cite{qin2026did} and \citet{qin2026copy} align or distill ViTs into linear attention.
\Tf{}~\cite{t5paper} establishes a correspondence between softmax attention and TTT, so the converted model inherits the pretrained weights; \ETf{} builds on this conversion and initializes the new TTT parameters.

\paragraph{Layer-Wise Initialization.}
Layer-wise fitting on unlabeled calibration data is standard in post-training quantization~\cite{adaround,brecq,gptq} and feature distillation~\cite{fitnets}, and layer-wise attention matching initializes linear attention~\cite{hedgehog,lolcats}.
Pretrained weights also initialize new models by function-preserving expansion~\cite{chen2016net2net,chen2022bert2bert}, learned growth~\cite{wang2023ligo}, weight selection~\cite{xu2024weightselection}, mimetic initialization~\cite{trockman2023mimetic} or teacher statistics~\cite{taylorcalibrate}.
For TTT, the fitted layer contains an inner gradient step, and differentiating through it relates the fit to meta-learning~\cite{finn2017maml}.

\section{Preliminaries}
\label{sec:prelim}\label{sec:background}

\subsection{Softmax Attention and Test-Time Training}
\paragraph{Softmax Attention.}
Given queries, keys, and values $Q,K,V\in\mathbb{R}^{N\times d}$, where $N$ denotes the sequence length and $d$ is the feature dimension of an attention head, standard softmax attention computes $\operatorname{softmax}(QK^\top/\sqrt d)\,V$.
The pairwise interactions between queries and keys introduce quadratic complexity with respect to sequence length.
From the perspective of an individual query, softmax attention can also be interpreted as a two-layer network whose weights are dynamically constructed from the keys and values~\cite{t5paper}.
This interpretation motivates replacing conventional attention with a TTT layer that maintains an adaptive inner model.

\paragraph{Test-Time Training.}
Unlike softmax attention, TTT represents sequence-dependent information through the parameters of an inner model, which are updated using the current input sequence~\cite{sun2024ttt}.
Following \Tf{}~\cite{t5paper}, we consider a SwiGLU inner model defined as
\begin{equation}
  f_W(x)=\big[\operatorname{SiLU}(xW_1)\odot(xW_3)\big]W_2,
  \label{eq:swiglu}
\end{equation}
where $W=\{W_1,W_2,W_3\}$ denotes the inner model parameters, $\operatorname{SiLU}$ is the sigmoid linear unit, and $\odot$ represents element-wise multiplication.
Given normalized keys $\widetilde K$ and values $V$, the inner model performs a gradient-based update:
\begin{equation}
  W'=W-\eta\nabla_W\mathcal{L}_{\mathrm{inner}}(W;\widetilde K,V),
  \label{eq:ttt}
\end{equation}
where $\eta$ is the inner learning rate.
Following \Tf{}, the inner objective for image classification is defined as
\begin{equation}
  \mathcal{L}_{\mathrm{inner}}=-\sum_{i=1}^{N} f_W(\widetilde k_i)^\top v_i.
  \label{eq:inner}
\end{equation}
The TTT output for a query $q$ is then computed using the updated parameters, $\operatorname{TTT}(q)=f_{W'}(q)$.
This formulation allows the inner model to adapt to the current sequence while maintaining linear complexity in sequence length, with a computational cost of $O(Nd^2)$.

\subsection{Converting Pretrained Vision Transformers}
\Tf{} converts pretrained Vision Transformers into linear-complexity architectures by replacing softmax attention layers with structurally compatible TTT modules.
The converted model inherits all pretrained parameters, including the query, key, value, and output projections $W_Q,W_K,W_V,W_O$, as well as the parameters of the remaining Transformer components.

To improve visual representation learning, \Tf{} applies instance normalization (IN) to keys and introduces depth-wise convolutions on queries and keys (DWC$_{QK}$).
Its enhanced variant, \Tfp{}, further combines TTT with a $5\times5$ neighborhood attention (NAT5)~\cite{natten} to capture local spatial dependencies.

However, the newly introduced TTT parameters
\begin{equation}
  \theta_{\mathrm{new}}=\{W_1,W_2,W_3,\mathrm{DWC}_Q,\mathrm{DWC}_K\}
  \label{eq:thetanew}
\end{equation}
have no counterparts in the teacher and are randomly initialized.

\section{Method}
\label{sec:method}

\subsection{Post-Update Alignment}
\label{sec:align}\label{sec:challenge}
The new parameters could be constructed analytically so that TTT approximates softmax attention.
For the SwiGLU inner model of \cref{eq:swiglu}, setting $W_3=0$ gives $\nabla_{W_1}\mathcal{L}_{\mathrm{inner}}=\nabla_{W_2}\mathcal{L}_{\mathrm{inner}}=0$, so the inner update leaves $W_1$ and $W_2$ unchanged and the layer takes a linear-attention form (\cref{prop:dead}).

The output of a TTT layer is evaluated with the updated weights $W'$ rather than the initial weights $W$.
We therefore fit the post-update output to the pretrained attention and impose no analytic form on the inner model.
Let $A_\ell$ denote the softmax attention at layer $\ell$ of the pretrained teacher, and let $T_\ell(\cdot\,;\theta_\ell)$ denote the corresponding TTT layer, evaluated with the updated weights $W'$ of \cref{eq:ttt}.
Given the teacher's intermediate representation $X_\ell$ of an image, we initialize each TTT layer by minimizing the normalized alignment loss
\begin{equation}
  \min_{\theta_\ell}\;\mathbb{E}_{X_\ell\sim\mathcal{D}}
  \left[\frac{\|T_\ell(X_\ell;\theta_\ell)-A_\ell(X_\ell)\|_F^2}{\|A_\ell(X_\ell)\|_F^2}\right],
  \label{eq:fit}
\end{equation}
where $\mathcal{D}$ is a set of unlabeled calibration images and $\|\cdot\|_F$ is the Frobenius norm. In practice, the numerator and denominator are summed over a mini-batch before the ratio is taken.
The optimized parameters are the new TTT parameters and the inherited attention projections of the layer,
\begin{equation}
  \theta_\ell=\theta_{\mathrm{new},\ell}\cup\{W_Q,W_K,W_V,W_O\}_\ell,
  \label{eq:thetal}
\end{equation}
and all other pretrained parameters stay unchanged.
\Cref{eq:fit} only requires input and output pairs from the teacher and an inner update that is differentiable with respect to $\theta_\ell$, so it also applies to other inner models, inner losses and update rules (\cref{app:theory}).

\subsection{Differentiating through the Inner Update}
\label{sec:fo}
The TTT output depends on the initialization through both the forward computation of the inner model and its input-dependent update.
For a fixed inner learning rate $\eta$, differentiating \cref{eq:ttt} gives
\begin{equation}
  \frac{dW'}{d\theta_\ell}=\underbrace{\frac{dW}{d\theta_\ell}}_{\text{direct}}-\eta\,\underbrace{\frac{d}{d\theta_\ell}\big(\nabla_W\mathcal{L}_{\mathrm{inner}}\big)}_{\text{adaptation}}.
  \label{eq:dwprime}
\end{equation}
The adaptation term describes how the initialization shapes the update itself.
A first-order approximation~\cite{finn2017maml,nichol2018reptile,rajeswaran2019imaml} drops this term to avoid second-order computation, and with it the influence of the initial state on the update.
\ETf{} keeps the full path and computes exact gradients through the inner update with automatic differentiation, so that \cref{eq:fit} is optimized for the layer that TTT actually executes.

\subsection{Layer-Wise Calibration}
\label{sec:stream}
Jointly optimizing all layers of the converted network with exact differentiation is costly in computation and memory.
Because each TTT layer in \cref{eq:fit} receives the teacher's representation $X_\ell$, its objective does not depend on the other layers, and the initialization separates into independent layer-wise problems.
Exact differentiation is then confined to the inner update of the current layer, without backpropagation through the network.
The teacher processes the calibration images once, and the input representations and attention outputs of each layer are cached in host memory,
\begin{equation}
  \mathcal{C}_\ell=\big\{\big(X_\ell^{(i)},A_\ell(X_\ell^{(i)})\big)\big\}_{i=1}^{M},
  \label{eq:cache}
\end{equation}
where $M$ is the number of calibration samples.
Only the layer being optimized and its calibration mini-batch are streamed to the GPU, where \ETf{} computes the TTT output after the inner update, evaluates \cref{eq:fit} and updates $\theta_\ell$ with Adam~\cite{adam}.
For diffusion models, we also use an online variant that resamples noisy latents and computes the corresponding teacher activations during calibration (\cref{app:gen_scale}).
The calibrated layers are finally assembled into the full TTT model, which can be used directly for inference or as the starting point of a short fine-tuning.

\section{Experiments}
\label{sec:exp}
\label{sec:setup}
We evaluate \ETf{} on image classification, other pretrained models and tasks, class-conditional generation and text-to-image generation, followed by ablations and an application to architecture design.
Following \Tf{}~\cite{t5paper}, all converted models inherit every pretrained weight.

\paragraph{Initialization and Fine-Tuning.}
\label{sec:ready}
Unless otherwise specified, \ETf{} fits each layer on 8{,}192 unlabeled calibration images with 30{,}000 Adam steps, and the remaining details are given in \cref{app:fit}.
We call the model after this fit, before any end-to-end fine-tuning, the \emph{zero-epoch} model.
We use the same fine-tuning recipe for random and \ETf{} initialization, adapting the original \Tf{} recipe to shorter schedules and adding logit knowledge distillation (KD)~\cite{distillation} from the teacher for classification. Generation uses the diffusion objectives of \Tf{} (\cref{app:setup}).

\subsection{Image Classification}
\label{sec:cls}\label{sec:efficiency}\label{sec:cost}
\paragraph{Setup.}
We convert DeiT-Tiny, DeiT-Small and DeiT-Base~\cite{deit} on ImageNet-1K~\cite{imagenet} into the two architectures of \Tf{}: \Tf{}, which replaces softmax attention with TTT, and \Tfp{}, which adds neighborhood attention.
\ETf{} and \ETfp{} denote these models initialized by our method.
DeiT-Tiny uses the checkpoint with global average pooling released with \Tf{}, and DeiT-Small and DeiT-Base use the public checkpoints with a class token.
\begin{table}[t]
\centering
\small
\caption{ImageNet-1K top-1 accuracy (\%) of \Tf{} and \Tfp{} models before and after fine-tuning. The last column reports the original 30-epoch \Tf{} results. MACs: multiply--accumulate operations per image, counted as in \Tf{}.}
\label{tab:cls}
\setlength{\tabcolsep}{2.6pt}
\resizebox{\columnwidth}{!}{%
\begin{tabular}{lcccccccc}
\toprule
 & & & \multicolumn{2}{c}{0 epochs} & \multicolumn{2}{c}{5 epochs} & 30 epochs \\
\cmidrule(lr){4-5}\cmidrule(lr){6-7}\cmidrule(lr){8-8}
Architecture & MACs & \cellcolor{teacherbg}Teacher & Random & \cellcolor{oursbg}\ETf{} & Random & \cellcolor{oursbg}\ETf{} & \Tf{} \\
\midrule
\Tf{}-T & 1.34G & \cellcolor{teacherbg}72.05 & 0.34 & \cellcolor{oursbg}70.41 & 69.84 & \cellcolor{oursbg}71.12 & 71.19 \\
\Tfp{}-T & 1.39G & \cellcolor{teacherbg}72.05 & 38.67 & \cellcolor{oursbgB}71.32 & 71.25 & \cellcolor{oursbgB}71.62 & 72.06 \\
\midrule
\Tf{}-S & 4.77G & \cellcolor{teacherbg}79.83 & \RANDS & \cellcolor{oursbg}78.10 & 77.71 & \cellcolor{oursbg}78.95 & -- \\
\Tfp{}-S & 4.86G & \cellcolor{teacherbg}79.83 & \RANDSP & \cellcolor{oursbgB}78.93 & 78.68 & \cellcolor{oursbgB}79.05 & -- \\
\midrule
\Tf{}-B & 17.9G & \cellcolor{teacherbg}81.80 & \RANDB & \cellcolor{oursbg}80.74 & 80.24 & \cellcolor{oursbg}81.15 & -- \\
\Tfp{}-B & 18.0G & \cellcolor{teacherbg}81.80 & \RANDBP & \cellcolor{oursbgB}81.25 & 80.95 & \cellcolor{oursbgB}81.24 & -- \\
\bottomrule
\end{tabular}}
\vskip -0.1in
\end{table}

\paragraph{Results.}
Randomly initialized \Tf{} models perform near chance, while \Tfp{} retains some accuracy through neighborhood attention (\cref{tab:cls}).
\begin{table}[t]
\centering
\small
\caption{Comparison with softmax-to-linear conversion methods using the same DeiT-T teacher. Baseline results are taken from \Tf{}.}
\label{tab:deit_tiny_compare}
\setlength{\tabcolsep}{3pt}
\resizebox{\columnwidth}{!}{%
\begin{tabular}{lcccc}
\toprule
Method & Epochs & Acc & \#Params & MACs \\
\midrule
Linear~\cite{linear_transformers} & 30 & 63.30 & 5.7M & 1.13G \\
LiT~\cite{lit} & 30 & 69.52 & 5.7M & 1.14G \\
CLEAR~\cite{clear} & 30 & 68.66 & 5.7M & 1.11G \\
Hedgehog~\cite{hedgehog} & 30 & NaN & 5.8M & 1.25G \\
\Tf{}~\cite{t5paper} & 30 & 71.19 & 6.2M & 1.34G \\
\midrule
\rowcolor{oursbg}\ETf{}-T & 0 & 70.41 & 6.2M & 1.34G \\
\rowcolor{oursbgB}\ETfp{}-T & 0 & 71.32 & 6.2M & 1.39G \\
\bottomrule
\end{tabular}}
\vskip -0.1in
\end{table}
Before fine-tuning, \ETf{} raises \Tf{}-T from 0.34\% to 70.41\%, and every \Tfp{} model comes within one point of its teacher, for example 81.25\% against 81.80\% for DeiT-B.
After the same 5-epoch fine-tuning, \ETf{} remains ahead of random initialization at every size, and \ETf{}-T reaches 71.12\%, against 71.19\% for the 30-epoch \Tf{}; results across fine-tuning seeds are reported in \cref{tab:cls_seeds}.
Without fine-tuning, \ETf{}-T is above the 30-epoch linear attention, LiT, CLEAR and Hedgehog conversions from the same teacher, and \ETfp{}-T is also above the 30-epoch \Tf{} (\cref{tab:deit_tiny_compare}).

\begin{table}[t]
\small
\centering
\caption{Conversion cost of \Tf{}-T on a single A100 80\,GB GPU. Memory denotes peak GPU memory for each stage, and floating-point operations (FLOPs) are counted at two per multiply--accumulate.}
\label{tab:cost}
\setlength{\tabcolsep}{3pt}
\resizebox{\columnwidth}{!}{%
\begin{tabular}{lrrr}
\toprule
Stage & Memory & Wall-clock (s) & FLOPs \\
\midrule
\ETf{} fit with streaming & 0.46\,GB & 3{,}106 & $6.0\times10^{15}$ \\
Fine-tuning for 5 epochs with KD & 22.4\,GB & 6{,}650 & $8.7\times10^{16}$ \\
\Tf{} recipe for 30 epochs & 21.9\,GB & 36{,}053 & $4.3\times10^{17}$ \\
\midrule
\multicolumn{2}{l}{Ratio to \ETf{} with 5 epochs} & 3.7$\times$ & 4.6$\times$ \\
\bottomrule
\end{tabular}}
\vskip -0.1in
\end{table}
\paragraph{Conversion Cost.}
The fit takes 0.86 GPU-hours, 9\% of the 30-epoch \Tf{} recipe, and with 5 epochs of fine-tuning it reaches comparable accuracy with a 3.7$\times$ reduction in conversion time (\cref{tab:cost}).
\begin{figure}[t]
\centering
\includegraphics[width=\columnwidth]{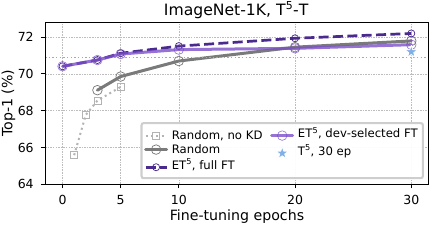}
\vspace{-2mm}
\caption{Fine-tuning \Tf{}-T on ImageNet-1K. Random initialization is evaluated with and without KD. For \ETf{}, we report full fine-tuning and the better of full fine-tuning and LoRA selected on dev1000 at each epoch budget; each budget is a separate run. The horizontal reference denotes the original 30-epoch \Tf{} result.}
\label{fig:epochs}
\end{figure}

\begin{figure}[t]
\centering
\includegraphics{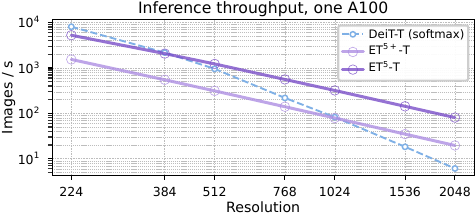}
\vskip -0.1in
\caption{Inference throughput of DeiT-T and its TTT variants across image resolutions. Measurements use FP16 autocast on one A100 GPU, with the largest batch size up to 256 that fits in memory.}
\label{fig:throughput}
\end{figure}

Random initialization needs about 20 epochs to reach the 5-epoch \ETf{} accuracy, and with longer training the two initializations reach similar accuracy (\cref{fig:epochs}).
The calibrated parameters favor a smaller learning-rate multiplier for the new parameters during fine-tuning (\cref{app:abl_opt}).
\ETf{} leaves the inference architecture of \Tf{} unchanged: at the largest batch that fits, \ETf{}-T overtakes DeiT-T in throughput from $512^2$ and processes 13$\times$ more images per second at $2048^2$ (\cref{fig:throughput}).

\subsection{Generalization across Pretrained Models}
\label{sec:general}
\begin{table}[t]
\centering
\small
\caption{Conversion of pretrained vision backbones without end-to-end fine-tuning. We report ImageNet top-1 accuracy and ADE20K mean intersection over union (mIoU) with the original Mask2Former heads. $^v$ImageNetV2~\cite{imagenetv2}; $^z$zero-shot head; $^n$1-nearest-neighbor on 1{,}000 ImageNetV2 images.}
\label{tab:general}
\setlength{\tabcolsep}{2.4pt}
\resizebox{\columnwidth}{!}{%
\begin{tabular}{lccccc}
\toprule
 & & \multicolumn{2}{c}{\Tf{}} & \multicolumn{2}{c}{\Tfp{}} \\
\cmidrule(lr){3-4}\cmidrule(lr){5-6}
Teacher & \cellcolor{teacherbg}Softmax & Random & \cellcolor{oursbg}\ETf{} & Random & \cellcolor{oursbgB}\ETfp{} \\
\midrule
\rowcolor{groupbg}\multicolumn{6}{l}{\emph{Classification (top-1 \%)}} \\
DeiT-III-L~\cite{deit3} & \cellcolor{teacherbg}84.78 & 0.10 & \cellcolor{oursbg}83.87 & 77.56 & \cellcolor{oursbgB}84.29 \\
DINOv2-L$^v$~\cite{dinov2} & \cellcolor{teacherbg}77.99 & 0.10 & \cellcolor{oursbg}76.87 & 0.20 & \cellcolor{oursbgB}77.35 \\
CLIP-L$^z$~\cite{clip} & \cellcolor{teacherbg}73.47 & 0.10 & \cellcolor{oursbg}71.30 & 2.89 & \cellcolor{oursbgB}72.25 \\
SigLIP-L$^z$~\cite{siglip} & \cellcolor{teacherbg}78.63 & 0.19 & \cellcolor{oursbg}76.69 & 22.25 & \cellcolor{oursbgB}77.64 \\
DeiT-B@$384^2$~\cite{deit} & \cellcolor{teacherbg}83.10 & 0.10 & \cellcolor{oursbg}81.24 & 58.02 & \cellcolor{oursbgB}81.88 \\
DINOv3-7B$^n$~\cite{dinov3} & \cellcolor{teacherbg}60.30 & 0.10 & \cellcolor{oursbg}59.60 & 18.10 & \cellcolor{oursbgB}61.10 \\
\midrule
\rowcolor{groupbg}\multicolumn{6}{l}{\emph{Semantic segmentation (mIoU)}} \\
DINOv2-L~\cite{dinov2} & \cellcolor{teacherbg}58.26 & 0.07 & \cellcolor{oursbg}52.77 & 0.03 & \cellcolor{oursbgB}55.19 \\
SigLIP-L~\cite{siglip} & \cellcolor{teacherbg}56.05 & 0.50 & \cellcolor{oursbg}51.25 & 3.24 & \cellcolor{oursbgB}53.91 \\
DeiT-III-L~\cite{deit3} & \cellcolor{teacherbg}51.54 & 0.25 & \cellcolor{oursbg}47.94 & 7.95 & \cellcolor{oursbgB}49.64 \\
\bottomrule
\end{tabular}}
\vskip -0.1in
\end{table}

We convert supervised, self-supervised and vision--language teachers up to DINOv3-7B without fine-tuning (\cref{tab:general}); with \Tfp{}, all six classifiers differ from their teachers by at most 1.22 points.
The largest teacher, DINOv3-7B, is fitted into \Tf{} layer by layer on one H100 GPU in 2.2 GPU-hours.
As Mask2Former~\cite{cheng2022mask2former} backbones on ADE20K~\cite{zhou2017ade20k} with the segmentation head unchanged, the converted \Tfp{} models reach 49.6 to 55.2 mIoU, while random initialization stays below 8 mIoU.
The calibration images need not come from the teacher's training distribution: fitting \Tf{}-T on ADE20K scenes or generated images instead of ImageNet gives 69.78\% and 69.81\%, close to the 70.41\% obtained with ImageNet images (\cref{tab:calib_shift}).
Narrow-domain driving frames from Virtual KITTI 2~\cite{cabon2020vkitti2} reach 66.60\%, and Gaussian noise gives 26.50\%.
\subsection{Class-Conditional Image Generation}
\label{sec:dit}
For generation, the TTT layer uses a two-layer multilayer perceptron as the inner model with an L2 inner loss, instead of SwiGLU with the dot-product loss of \cref{eq:inner}.

Following \Tf{}, we convert the pretrained DiT-XL/2~\cite{dit} at $256{\times}256$ into DiT$^5$, which replaces all 28 attention blocks with TTT layers that add depth-wise convolutions on queries and keys and neighborhood attention.
The standard fit uses 512 ImageNet training images at two timesteps each with 3{,}000 Adam steps per block, and a scaled fit described in \cref{app:gen_scale} streams fresh samples from a larger pool of training latents.
We report Fr\'echet Inception Distance (FID)~\cite{fid} and Inception Score (IS)~\cite{IS} with the sampler of DiT$^5$, on 50K samples in \cref{tab:dit_main_results} and on 10K samples in \cref{tab:dit_zero}.
\begin{table}[t]
\centering
\caption{Class-conditional image generation on ImageNet $256{\times}256$, evaluated by FID-50K and IS. FT-Ratio denotes fine-tuning epochs relative to teacher training, and Replace denotes the fraction of attention blocks replaced.}
\label{tab:dit_main_results}
\resizebox{\columnwidth}{!}{%
\begin{tabular}{lcccccc}
\toprule
Model & Epochs & FT-Ratio & FID$\downarrow$ & IS$\uparrow$ & Replace & Distill \\
\midrule
\rowcolor{teacherbg}DiT-XL/2~\cite{dit} & 1400 & - & 2.27 & 278.2 & - & - \\
\midrule
LiT-XL/2~\cite{lit} & 280 & 20\% & 2.32 & 265.2 & 100\% & \cmark \\
Hyena-X~\cite{grafting} & $\sim$28 & 2\% & 2.74 & 273.30 & 50\% & \xmark \\
Hyena-Y~\cite{grafting} & $\sim$28 & 2\% & 2.72 & 273.37 & 50\% & \xmark \\
\midrule
DiT$^5$-XL/2~\cite{t5paper} & 8 & 0.57\% & 2.48 & 267.9 & 100\% & \xmark \\
\rowcolor{oursbg}\ETf{}-XL/2 & 0 & 0\% & 9.56 & 157.1 & 100\% & \xmark \\
\rowcolor{oursbg}\ETf{}-XL/2 & 1 & 0.07\% & 3.94 & 220.1 & 100\% & \xmark \\
\rowcolor{oursbg}\ETf{}-XL/2 & 5 & 0.36\% & 2.50 & 257.1 & 100\% & \xmark \\
\bottomrule
\end{tabular}}
\vskip -0.1in
\end{table}
\begin{table}[t]
\centering
\small
\caption{DiT-XL/2 conversion with extended calibration and LoRA fine-tuning, evaluated by FID-10K and IS at $256{\times}256$ with exponential moving average (EMA) weights. Fit lists GPU-hours and steps per block.}
\label{tab:dit_zero}
\setlength{\tabcolsep}{3pt}
\resizebox{\columnwidth}{!}{%
\begin{tabular}{lcccc}
\toprule
Model & Fit & Fine-tuning & FID$\downarrow$ & IS$\uparrow$ \\
\midrule
\rowcolor{teacherbg}DiT-XL/2~\cite{dit} & -- & -- & 4.75 & 284.3 \\
\rowcolor{oursbg}\ETf{}-XL/2 & 2.0\,h / 12K & -- & 5.71 & 261.1 \\
\rowcolor{oursbg}\ETf{}-XL/2 & 5.0\,h / 30K & -- & 5.57 & 265.9 \\
\midrule
Random + LoRA & -- & 1 ep LoRA & 174.07 & 7.0 \\
\rowcolor{oursbg}\ETf{}-XL/2 + LoRA & 2.0\,h / 12K & 1 ep LoRA & \textbf{5.25} & \textbf{264.7} \\
\bottomrule
\end{tabular}}
\vskip -0.1in
\end{table}

Without fine-tuning, \ETf{} reaches FID-50K 9.56, and after 5 epochs it reaches 2.50, against 2.48 for the 8-epoch DiT$^5$ (\cref{tab:dit_main_results}).
With the scaled fit, the zero-epoch FID-10K drops to 5.57, against 4.75 for the teacher (\cref{tab:dit_zero}).
After one epoch of LoRA, the EMA weights from \ETf{} reach 5.25, while those from random initialization are still at 174.07; raw-weight results are in \cref{app:dit_ft}.
Conversion at $512{\times}512$ remains harder: replacing all blocks gives FID-10K 9.99 after the longer calibration, against 5.37 for the teacher (\cref{app:gen_res}).

\subsection{Text-to-Image Generation}
\label{sec:sd35}
Following \Tf{}, we convert SD3.5~\cite{esser2024scaling} by replacing the image-token self-attention of 13 blocks and the joint attention of the last 5 blocks with TTT layers.
\ETf{} fits each layer on 896 generated image--caption pairs~\cite{lehduong2024fluxgenerated}.
We report DPG-Bench~\cite{hu2024ella} and GenEval~\cite{ghosh2023geneval} at $1024{\times}1024$, with per-category scores in \cref{tab:sd35_full}.
\begin{table}[t]
\centering
\small
\caption{Text-to-image generation and conversion cost on SD3.5-Medium. Cost is measured in H100 GPU-hours, and memory denotes peak GPU memory during conversion.}
\label{tab:sd35_main_results}\label{tab:conv_cost}
\setlength{\tabcolsep}{2.6pt}
\resizebox{\columnwidth}{!}{%
\begin{tabular}{lccccc}
\toprule
Method & FT steps & DPG$\uparrow$ & GenEval$\uparrow$ & GPU-h$\downarrow$ & Peak mem.$\downarrow$ \\
\midrule
\rowcolor{teacherbg}SD3.5-Medium & -- & 84.16 & 0.67 & -- & -- \\
\midrule
SD3.5-\Tf{} (full FT) & 3{,}000 & 83.81 & \underline{0.70} & 24.6 & 57.6\,GB \\
SD3.5-\Tf{}, random + LoRA & 800 & 78.63 & 0.52 & 6.4 & 25.9\,GB \\
\rowcolor{oursbg}SD3.5-\ETf{} & 0 & \underline{84.23} & 0.65 & \textbf{2.3} & \textbf{24.2\,GB} \\
\rowcolor{oursbg}SD3.5-\ETf{} + LoRA & 800 & \textbf{85.46} & \textbf{0.71} & 8.7 & 25.9\,GB \\
\midrule
\rowcolor{teacherbg}SD3.5-Medium + LoRA & 800 & 85.08 & 0.72 & -- & -- \\
\bottomrule
\end{tabular}}
\vskip -0.1in
\end{table}

\begin{figure}[t]
\centering
\includegraphics[width=\columnwidth]{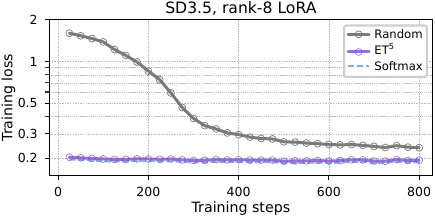}
\vspace{-2mm}
\caption{Training loss over 800 rank-8 LoRA steps on SD3.5. The same adaptation recipe is applied to the softmax teacher and to the converted model with random or \ETf{} initialization.}
\label{fig:sd35_loss}
\end{figure}

Without end-to-end fine-tuning, \ETf{} reaches a DPG-Bench score of 84.23, against 84.16 for the teacher, in 2.3 GPU-hours, while GenEval decreases from 0.67 to 0.65 (\cref{tab:sd35_main_results,fig:sd35_pairs}).
With 112 instead of 896 calibration images, the zero-step score is 83.93 (\cref{tab:sd35_calib}).
After 800 LoRA steps, \ETf{} reaches 85.46, against 85.08 for the teacher under the same recipe, 78.63 for random initialization and 83.81 for 3{,}000 steps of full fine-tuning.
Its LoRA training loss stays close to that of the teacher (\cref{fig:sd35_loss}).

The zero-step model uses 2.3 instead of 24.6 GPU-hours, and the LoRA model 8.7, a 2.8$\times$ reduction.
\begin{table}[t]
\centering
\small
\caption{Inference cost of SD3.5 on one H200 GPU with 28 sampling steps and classifier-free guidance. TMACs: tera multiply--accumulate operations per transformer forward pass; latency counts denoising only. All converted models share the \Tf{} architecture.}
\label{tab:sd35_cost}
\setlength{\tabcolsep}{3.5pt}
\begin{tabular}{llccc}
\toprule
Resolution & Model & TMACs & Latency (s) & Speedup \\
\midrule
\multirow{2}{*}{$1024^2$} & \cellcolor{teacherbg}SD3.5-Medium & \cellcolor{teacherbg}5.62 & \cellcolor{teacherbg}25.70 & \cellcolor{teacherbg}1.00$\times$ \\
 & \cellcolor{oursbg}SD3.5-\ETf{} & \cellcolor{oursbg}4.71 & \cellcolor{oursbg}19.45 & \cellcolor{oursbg}1.32$\times$ \\
\midrule
\multirow{2}{*}{$2048^2$} & \cellcolor{teacherbg}SD3.5-Medium & \cellcolor{teacherbg}44.69 & \cellcolor{teacherbg}257.26 & \cellcolor{teacherbg}1.00$\times$ \\
 & \cellcolor{oursbg}SD3.5-\ETf{} & \cellcolor{oursbg}29.89 & \cellcolor{oursbg}156.73 & \cellcolor{oursbg}1.64$\times$ \\
\bottomrule
\end{tabular}
\vskip -0.1in
\end{table}
The full calibration peaks at 24.2\,GB of GPU memory with the teacher activations kept in host memory (\cref{app:sd35_cost}), and the converted model runs 1.32$\times$ and 1.64$\times$ faster than the teacher at $1024^2$ and $2048^2$ (\cref{tab:sd35_cost}).

\subsection{Ablation and Analysis}
\label{sec:ablation}\label{sec:analysis}
\begin{table}[t]
\centering
\small
\caption{Initialization methods for \Tf{}-T and \Tfp{}-T. Exact grad. marks differentiation through the inner update; Rel. error and Attn. corr. are the held-out alignment error and the effective-attention correlation with the teacher; the last two columns give zero-epoch top-1 accuracy.}
\label{tab:fo}
\setlength{\tabcolsep}{2.3pt}
\resizebox{\columnwidth}{!}{%
\begin{tabular}{lcccccc}
\toprule
Method & Fitted params & Exact grad. & Rel. error & Attn. corr. & \Tf{}-T & \Tfp{}-T \\
\midrule
Random init. & -- & -- & 0.638 & 0.54 & 0.34 & 38.67 \\
Least-squares $W_3$ & $W_3$ & -- & 0.444 & 0.55 & 1.07 & 51.95 \\
Zeroth-order & new & -- & 0.394 & -- & 2.44 & 53.16 \\
First-order & new + proj. & \xmark & 0.091 & 0.64 & 65.47 & 68.78 \\
New only & new & \cmark & 0.052 & 0.84 & 68.57 & 70.58 \\
\rowcolor{oursbg}\ETf{} & new + proj. & \cmark & 0.036 & 0.85 & 70.41 & 71.32 \\
\bottomrule
\end{tabular}}
\vskip -0.1in
\end{table}

\begin{figure}[t]
\centering
\includegraphics[width=\columnwidth]{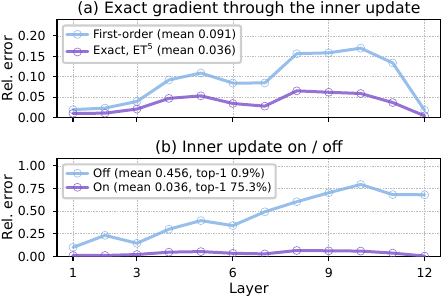}
\vspace{-2mm}
\caption{Layer-wise alignment error of \Tf{}-T. (a) First-order versus exact differentiation during calibration. (b) The calibrated model evaluated with and without the inner update. Disabling the update reduces dev1000 accuracy from 75.3\% to 0.9\%.}
\label{fig:mech}
\end{figure}

\paragraph{Initialization Methods.}
A least-squares $W_3$ improves \Tf{}-T from 0.34\% to 1.07\%, and a zeroth-order search to 2.44\% (\cref{tab:fo}).
Fitting the post-update output with first-order gradients reaches 65.47\%, and differentiating through the inner update reaches 70.41\%; fitting the inherited projections adds 1.84 points over fitting the new parameters alone.
The effective attention follows the same order (\cref{fig:obs}), with a correlation to the teacher of 0.85 for \ETf{} and 0.64 for the first-order fit.
The first-order and exact gradients agree at random initialization but separate as calibration converges, and a longer first-order fit does not close the gap (\cref{fig:mech}a, \cref{app:abl_fo}).

\ifdefined\obsW\else\newlength{\obsW}\fi
\ifdefined\obsG\else\newlength{\obsG}\fi
\begin{figure}[t]
\centering
\setlength{\obsG}{0.004\columnwidth}%
\setlength{\obsW}{0.163\columnwidth}%
{\scriptsize\makebox[\obsW]{Input}\hspace{\obsG}\makebox[\obsW]{Teacher}\hspace{\obsG}\makebox[\obsW]{Random}\hspace{\obsG}\makebox[\obsW]{Closed form}\hspace{\obsG}\makebox[\obsW]{First-order}\hspace{\obsG}\makebox[\obsW]{\ETf{}}}\\[1pt]
\includegraphics[width=\obsW]{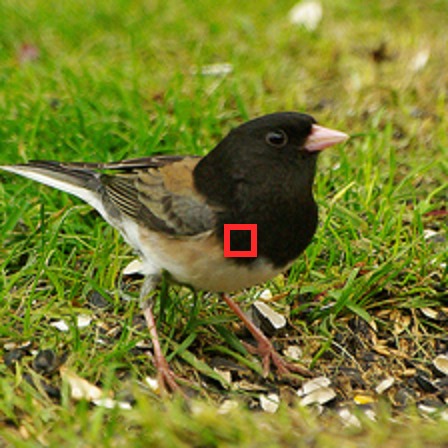}\hspace{\obsG}\includegraphics[width=\obsW]{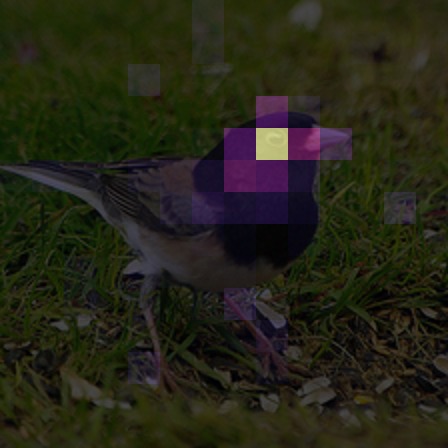}\hspace{\obsG}\includegraphics[width=\obsW]{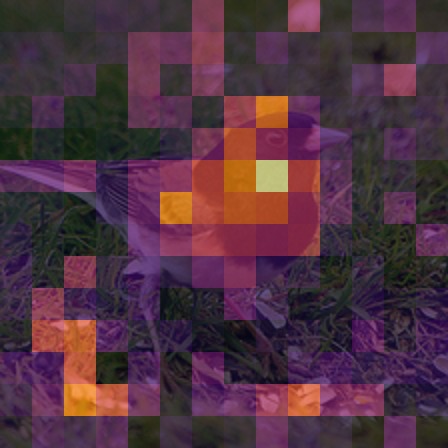}\hspace{\obsG}\includegraphics[width=\obsW]{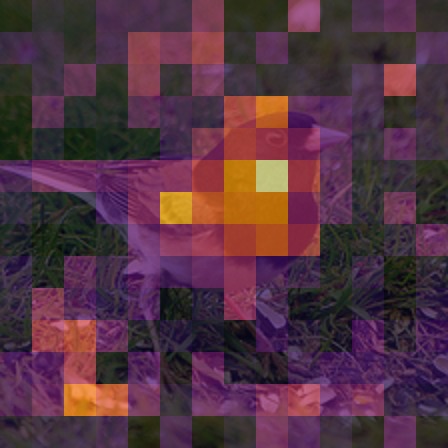}\hspace{\obsG}\includegraphics[width=\obsW]{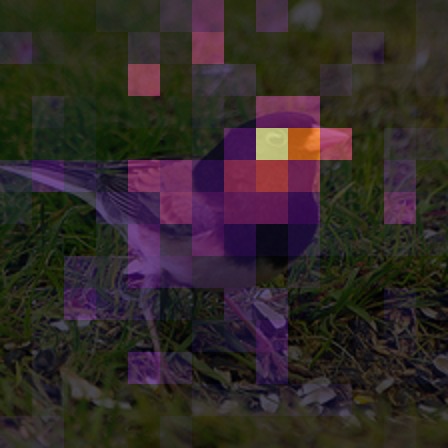}\hspace{\obsG}\includegraphics[width=\obsW]{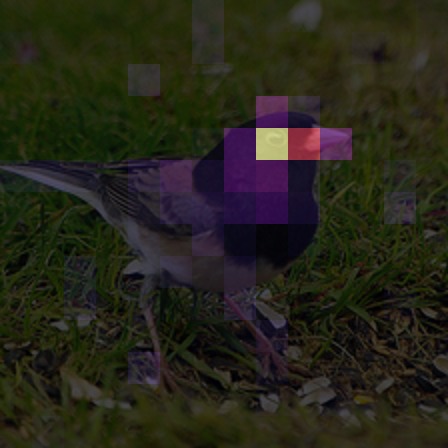}\\[1pt]
{\scriptsize\makebox[\obsW]{}\hspace{\obsG}\makebox[\obsW]{1.00}\hspace{\obsG}\makebox[\obsW]{0.54}\hspace{\obsG}\makebox[\obsW]{0.55}\hspace{\obsG}\makebox[\obsW]{0.64}\hspace{\obsG}\makebox[\obsW]{0.85}}
\vspace{-2mm}
\caption{Effective attention under different initialization methods. The maps show $\|\partial o_q/\partial v_i\|$ for one query patch (red box) in layer 9 of \Tf{}-T, normalized by their respective maxima. The numbers report the mean Pearson correlation with the teacher over 32 images and four query patches in each of four layers.}
\label{fig:obs}
\end{figure}

\paragraph{Gradient Path Ablation.}
The adaptation term in \cref{eq:dwprime} has two components: the Hessian path captures the dependence of the inner gradient on the inner weights, and the mixed path captures its dependence on the keys and values and propagates to their projections.
We keep one component at a time during calibration and leave the forward computation unchanged.
Both components contribute to the improvement over the first-order fit, with the mixed path accounting for a larger share of the gain (\cref{tab:gradpath}).
Both are negligible at random initialization and become a large part of the exact gradient as calibration converges, most strongly in the last layers.
In contrast, linearizing the post-update readout around the initial weights has little effect on accuracy, and fixing $W_3=0$ throughout calibration, which keeps $W_1$ and $W_2$ unchanged by the inner update, stays about one point below \ETf{}.
\begin{table}[!htb]
\centering
\small
\caption{Ablation of gradient paths and readout functions in \ETf{}. Results are zero-epoch ImageNet-1K top-1 accuracy of \Tf{}-T.}
\label{tab:gradpath}
\setlength{\tabcolsep}{3pt}
\resizebox{\columnwidth}{!}{%
\begin{tabular}{cccccc}
\toprule
First-order & Hessian only & Mixed only & \cellcolor{oursbg}Exact & Linearized & $W_3=0$ \\
\midrule
65.47 & 69.16 & 69.97 & \cellcolor{oursbg}70.41 & 70.28 & 69.37 \\
\bottomrule
\end{tabular}}
\vskip -0.1in
\end{table}

\begin{figure}[t]
\centering
\includegraphics[width=0.62\columnwidth]{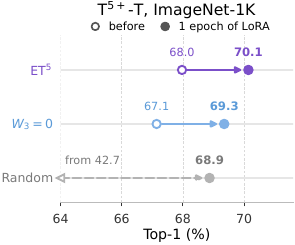}
\vspace{-2mm}
\caption{Effect of initialization on short-budget fine-tuning. ImageNet-1K top-1 accuracy of \Tfp{}-T before (hollow markers) and after (filled markers) one epoch of LoRA. The closed-form initialization sets $W_3=0$ and corresponds to zero-gate initialization A in \cref{tab:init}.}
\label{fig:init}
\end{figure}

\paragraph{Role of the Inner Update.}
We disable the inner update after calibration by setting $\eta=0$.
The mean alignment error of \Tf{}-T increases from 0.036 to 0.456, and top-1 on a 1{,}000-image development split of the ImageNet training set (dev1000) drops from 75.3\% to 0.9\% (\cref{fig:mech}b, \cref{tab:inner}).
\Cref{fig:init} compares \ETf{} with zero-gate initializations that set $W_3=0$.

Both improve the initial accuracy, but after one epoch of LoRA the zero-gate initializations lead random initialization by less than 0.5 points, while \ETf{} leads by 1.27 points (\cref{tab:init}).

\paragraph{Comparison with Distillation.}
We compare layer-wise calibration with end-to-end distillation from random initialization using the same 8{,}192 images (\cref{tab:fair_main}).
On \Tf{}-T, distillation reaches 68.03\% at the GPU time $B$ of the fit and 70.68\% at $16B$, while \ETf{} reaches 70.41\% at $B$.
On \Tfp{}-T, distillation remains below \ETf{} at $16B$.
\begin{table}[!htb]
\centering
\small
\caption{\ETf{} versus distillation from random initialization under matched data and compute budgets. $B$ denotes the GPU time of \ETf{} calibration, and Attn. adds an attention-output loss~\cite{qin2026copy}.}
\label{tab:fair_main}
\setlength{\tabcolsep}{3pt}
\begin{tabular}{llccc}
\toprule
Initialization & Objective & Budget & \Tf{}-T & \Tfp{}-T \\
\midrule
Random & KD & $B$ & 67.62 & 69.68 \\
Random & KD + Attn. & $B$ & 68.03 & 69.66 \\
Random & KD + Attn. & $4B$ & 69.84 & 70.75 \\
Random & KD + Attn. & $16B$ & \textbf{70.68} & 71.21 \\
\rowcolor{oursbg}\ETf{} & Fit & $B$ & 70.41 & \textbf{71.32} \\
\bottomrule
\end{tabular}
\vskip -0.1in
\end{table}

\subsection{Low-Cost Architecture Design}
\label{sec:judge}\label{sec:devarch}
\begin{table}[!htb]
\centering
\small
\caption{Ranking TTT architecture variants without end-to-end fine-tuning. Kendall's $\tau$ measures rank agreement with the 30-epoch results of \Tf{}.}
\label{tab:arch_main}
\setlength{\tabcolsep}{2.5pt}
\resizebox{\columnwidth}{!}{%
\begin{tabular}{lccc}
\toprule
Design & \Tf{} (30 ep) & \ETf{} (0 ep) & Kendall $\tau$ \\
\midrule
Inner (frozen) & SwiGLU & SwiGLU & 0.87 \\
Inner (fine-tuned) & SwiGLU & SwiGLU & 1.00 \\
Key norm. & IN & IN & 0.60 \\
Locality & DWC + NAT5 & DWC + NAT5 & 0.87 \\
\midrule
GPU-h per candidate & 10.0 & \textbf{0.05} & \\
\bottomrule
\end{tabular}}
\vskip -0.1in
\end{table}
Zero-cost proxies rank architectures without training~\cite{mellor2021naswot,abdelfattah2021zerocost}. We instead rank TTT architectures by their accuracy after a short \ETf{} calibration, before end-to-end training.
\paragraph{Architecture Ranking.}
We implement every variant in the design tables of \Tf{} and rank them by zero-epoch accuracy after a short calibration (\cref{app:arch}).
The highest-ranked variant is the design that \Tf{} chose after 30 epochs of training in all four comparisons, and the ranking of inner models agrees exactly with the 30-epoch ranking when the inherited parameters are fine-tuned (\cref{tab:arch_main}).
Each candidate costs 0.05 instead of 10.0 GPU-hours.
The agreement is lower for key normalization ($\tau=0.60$).
\paragraph{Architecture Search.}
Decomposing the teacher's attention outputs by key distance shows that the calibrated layers miss part of the contribution of nearby tokens, and that explicit locality modules reduce this error (\cref{app:lepe7}).
Guided by this, we screen single and combined modifications of \Tf{}-T and \Tfp{}-T by the held-out Kullback--Leibler (KL) divergence between teacher and student after a short calibration (\cref{app:search}).
A $7\times7$ locally enhanced positional encoding~\cite{cswin} (LePE7) lowers the held-out KL of \Tf{}-T by 17\% at 1.7\% extra computation, and we take it forward to fine-tuning.
\Tf{}-T with LePE7 reaches 70.58\% before fine-tuning and 71.49\% after 5 epochs, above the 30-epoch \Tf{} (71.19\%), and the gain holds over 3 seeds (\cref{tab:lepe7}).
\begin{table}[!htb]
\centering
\small
\caption{ImageNet-1K top-1 of the architecture found by the zero-epoch search, before and after 5 epochs of fine-tuning with KD; the last column gives the mean and standard deviation over 3 seeds.}
\label{tab:lepe7}
\setlength{\tabcolsep}{3pt}
\resizebox{\columnwidth}{!}{%
\begin{tabular}{lcccc}
\toprule
Architecture & MACs (G) & 0 ep & 5 ep & 5 ep, 3 seeds \\
\midrule
\Tf{}-T & 1.338 & 70.41 & 71.12 & 71.11{\scriptsize$\pm$0.02} \\
\rowcolor{oursbg}\Tf{}-T + LePE7 & 1.360 & \textbf{70.58} & \textbf{71.49} & \textbf{71.43}{\scriptsize$\pm$0.07} \\
\bottomrule
\end{tabular}}
\vskip -0.1in
\end{table}

\FloatBarrier
\section{Conclusion}
\label{sec:conclusion}
We introduced \ETf{}, a layer-wise initialization method that matches the post-update output of TTT layers to pretrained softmax attention.
\ETf{} converts vision backbones and diffusion models with far less end-to-end fine-tuning, while keeping the inference efficiency of the converted architectures.
The calibrated models also provide a starting point for evaluating and designing new TTT layers.
Code will be made publicly available.\label{zz:conclusion_end}

\ifdefined\ETFANON
\section*{Impact Statement}
\label{sec:impact}
This paper presents work whose goal is to advance the field of Machine Learning.
There are many potential societal consequences of our work, none of which we feel must be specifically highlighted here.
\fi

\ifdefined\ETFANON
\section*{AI Disclosure Statement}
Generative AI assistants were used to help write and debug code, run and summarize experiments, and draft and edit the text of this paper.
The authors directed the research, verified all reported results, and take full responsibility for the content of this paper.
\fi

\bibliography{references}

@inproceedings{
vit,
title={An Image is Worth 16x16 Words: Transformers for Image Recognition at Scale},
author={Alexey Dosovitskiy and Lucas Beyer and Alexander Kolesnikov and Dirk Weissenborn and Xiaohua Zhai and Thomas Unterthiner and Mostafa Dehghani and Matthias Minderer and Georg Heigold and Sylvain Gelly and Jakob Uszkoreit and Neil Houlsby},
booktitle={International Conference on Learning Representations},
year={2021},
url={https://openreview.net/forum?id=YicbFdNTTy}
}

@inproceedings{deit,
  title={Training data-efficient image transformers \& distillation through attention},
  author={Touvron, Hugo and Cord, Matthieu and Douze, Matthijs and Massa, Francisco and Sablayrolles, Alexandre and J{\'e}gou, Herv{\'e}},
  booktitle={International conference on machine learning},
  pages={10347--10357},
  year={2021},
  organization={PMLR}
}

@inproceedings{linear_transformers,
  title={Transformers are rnns: Fast autoregressive transformers with linear attention},
  author={Katharopoulos, Angelos and Vyas, Apoorv and Pappas, Nikolaos and Fleuret, Fran{\c{c}}ois},
  booktitle={International conference on machine learning},
  pages={5156--5165},
  year={2020},
  organization={PMLR}
}

@inproceedings{
sun2024ttt,
title={Learning to (Learn at Test Time): {RNN}s with Expressive Hidden States},
author={Yu Sun and Xinhao Li and Karan Dalal and Jiarui Xu and Arjun Vikram and Genghan Zhang and Yann Dubois and Xinlei Chen and Xiaolong Wang and Sanmi Koyejo and Tatsunori Hashimoto and Carlos Guestrin},
booktitle={Forty-second International Conference on Machine Learning},
year={2025},
url={https://openreview.net/forum?id=wXfuOj9C7L}
}

@inproceedings{
t5paper,
title={Linearizing Vision Transformer with Test-Time Training},
author={Yining Li and Dongchen Han and Zeyu Liu and Hanyi Wang and Yulin Wang and Gao Huang},
booktitle={Forty-third International Conference on Machine Learning},
year={2026},
url={https://openreview.net/forum?id=bBylXHoUTl}
}

@inproceedings{hedgehog,
  title={The hedgehog \& the porcupine: Expressive linear attentions with softmax mimicry},
  author={Zhang, Michael and Bhatia, Kush and Kumbong, Hermann and R{\'e}, Christopher},
  booktitle={International Conference on Learning Representations},
  volume={2024},
  pages={53551--53580},
  year={2024}
}

@inproceedings{lolcats,
  title={Lolcats: On low-rank linearizing of large language models},
  author={Zhang, Michael and Arora, Simran and Chalamala, Rahul and Spector, Benjamin and Wu, Alan and Ramesh, Krithik and Singhal, Aaryan and R{\'e}, Christopher},
  booktitle={International Conference on Learning Representations},
  volume={2025},
  pages={46200--46253},
  year={2025}
}

@article{taylorcalibrate,
  title={Taylor-Calibrate: Principled Initialization for Hybrid Linear Attention Distillation},
  author={Zhou, Zhongzhu and Wu, Qingyang and Wang, Junxiong and Mishra, Mayank and Song, Shuaiwen Leon and Athiwaratkun, Ben and Xu, Chenfeng},
  journal={arXiv preprint arXiv:2606.16429},
  year={2026}
}

@inproceedings{natten,
  title={Neighborhood attention transformer},
  author={Hassani, Ali and Walton, Steven and Li, Jiachen and Li, Shen and Shi, Humphrey},
  booktitle={2023 IEEE/CVF Conference on Computer Vision and Pattern Recognition (CVPR)},
  pages={6185--6194},
  year={2023},
  organization={IEEE}
}

@inproceedings{
lora,
title={Lo{RA}: Low-Rank Adaptation of Large Language Models},
author={Edward J Hu and yelong shen and Phillip Wallis and Zeyuan Allen-Zhu and Yuanzhi Li and Shean Wang and Lu Wang and Weizhu Chen},
booktitle={International Conference on Learning Representations},
year={2022},
url={https://openreview.net/forum?id=nZeVKeeFYf9}
}

@article{distillation,
  title={Distilling the knowledge in a neural network},
  author={Hinton, Geoffrey and Vinyals, Oriol and Dean, Jeff},
  journal={arXiv preprint arXiv:1503.02531},
  year={2015}
}

@article{imagenet,
  title={Imagenet large scale visual recognition challenge},
  author={Russakovsky, Olga and Deng, Jia and Su, Hao and Krause, Jonathan and Satheesh, Sanjeev and Ma, Sean and Huang, Zhiheng and Karpathy, Andrej and Khosla, Aditya and Bernstein, Michael and others},
  journal={International journal of computer vision},
  volume={115},
  number={3},
  pages={211--252},
  year={2015},
  publisher={Springer}
}

@inproceedings{
adamw,
title={Decoupled Weight Decay Regularization},
author={Ilya Loshchilov and Frank Hutter},
booktitle={International Conference on Learning Representations},
year={2019},
url={https://openreview.net/forum?id=Bkg6RiCqY7},
}

@article{mamba2,
  title={Transformers are SSMs: Generalized models and efficient algorithms through structured state space duality},
  author={Dao, Tri and Gu, Albert},
  journal={arXiv preprint arXiv:2405.21060},
  year={2024}
}

@inproceedings{gdn,
  title={Gated delta networks: Improving mamba2 with delta rule},
  author={Yang, Songlin and Kautz, Jan and Hatamizadeh, Ali},
  booktitle={International Conference on Learning Representations},
  volume={2025},
  pages={29687--29707},
  year={2025}
}

@article{deltanet,
  title={Parallelizing linear transformers with the delta rule over sequence length},
  author={Yang, Songlin and Wang, Bailin and Zhang, Yu and Shen, Yikang and Kim, Yoon},
  journal={Advances in neural information processing systems},
  volume={37},
  pages={115491--115522},
  year={2024}
}

@article{gla,
  title={Gated linear attention transformers with hardware-efficient training},
  author={Yang, Songlin and Wang, Bailin and Shen, Yikang and Panda, Rameswar and Kim, Yoon},
  journal={arXiv preprint arXiv:2312.06635},
  year={2023}
}

@inproceedings{lit,
  title={LiT: Delving into a Simple Linear Diffusion Transformer for Image Generation},
  author={Wang, Jiahao and Kang, Ning and Yao, Lewei and Chen, Mengzhao and Wu, Chengyue and Zhang, Songyang and Xue, Shuchen and Liu, Yong and Wu, Taiqiang and Liu, Xihui and others},
  booktitle={2025 IEEE/CVF International Conference on Computer Vision (ICCV)},
  pages={16068--16078},
  year={2025},
  organization={IEEE}
}

@inproceedings{
performer,
title={Rethinking Attention with Performers},
author={Krzysztof Marcin Choromanski and Valerii Likhosherstov and David Dohan and Xingyou Song and Andreea Gane and Tamas Sarlos and Peter Hawkins and Jared Quincy Davis and Afroz Mohiuddin and Lukasz Kaiser and David Benjamin Belanger and Lucy J Colwell and Adrian Weller},
booktitle={International Conference on Learning Representations},
year={2021},
url={https://openreview.net/forum?id=Ua6zuk0WRH}
}

@inproceedings{vit3,
  title={{ViT}$^3$: Unlocking Test-Time Training in Vision},
  author={Han, Dongchen and Li, Yining and Li, Tianyu and Cao, Zixuan and Wang, Ziming and Song, Jun and Cheng, Yu and Zheng, Bo and Huang, Gao},
  booktitle={Proceedings of the IEEE/CVF Conference on Computer Vision and Pattern Recognition},
  pages={51--61},
  year={2026}
}

@inproceedings{swin,
  title={Swin transformer: Hierarchical vision transformer using shifted windows},
  author={Liu, Ze and Lin, Yutong and Cao, Yue and Hu, Han and Wei, Yixuan and Zhang, Zheng and Lin, Stephen and Guo, Baining},
  booktitle={2021 IEEE/CVF international conference on computer vision (ICCV)},
  pages={9992--10002},
  year={2021},
  organization={Ieee}
}

@inproceedings{frankle2020lmc,
  title={Linear mode connectivity and the lottery ticket hypothesis},
  author={Frankle, Jonathan and Dziugaite, Gintare Karolina and Roy, Daniel and Carbin, Michael},
  booktitle={International conference on machine learning},
  pages={3259--3269},
  year={2020},
  organization={PMLR}
}

@article{neyshabur2020transferred,
  title={What is being transferred in transfer learning?},
  author={Neyshabur, Behnam and Sedghi, Hanie and Zhang, Chiyuan},
  journal={Advances in neural information processing systems},
  volume={33},
  pages={512--523},
  year={2020}
}

@inproceedings{finn2017maml,
  title={Model-agnostic meta-learning for fast adaptation of deep networks},
  author={Finn, Chelsea and Abbeel, Pieter and Levine, Sergey},
  booktitle={International conference on machine learning},
  pages={1126--1135},
  year={2017},
  organization={PMLR}
}

@article{nichol2018reptile,
  title={On first-order meta-learning algorithms},
  author={Nichol, Alex and Achiam, Joshua and Schulman, John},
  journal={arXiv preprint arXiv:1803.02999},
  year={2018}
}

@article{malladi2023mezo,
  title={Fine-tuning language models with just forward passes},
  author={Malladi, Sadhika and Gao, Tianyu and Nichani, Eshaan and Damian, Alex and Lee, Jason D and Chen, Danqi and Arora, Sanjeev},
  journal={Advances in Neural Information Processing Systems},
  volume={36},
  pages={53038--53075},
  year={2023}
}

@inproceedings{mellor2021naswot,
  title={Neural architecture search without training},
  author={Mellor, Joe and Turner, Jack and Storkey, Amos and Crowley, Elliot J},
  booktitle={International conference on machine learning},
  pages={7588--7598},
  year={2021},
  organization={PMLR}
}

@inproceedings{
abdelfattah2021zerocost,
title={Zero-Cost Proxies for Lightweight {\{}NAS{\}}},
author={Mohamed S Abdelfattah and Abhinav Mehrotra and {\L}ukasz Dudziak and Nicholas Donald Lane},
booktitle={International Conference on Learning Representations},
year={2021},
url={https://openreview.net/forum?id=0cmMMy8J5q}
}

@inproceedings{esser2024scaling,
  title={Scaling rectified flow transformers for high-resolution image synthesis},
  author={Esser, Patrick and Kulal, Sumith and Blattmann, Andreas and Entezari, Rahim and M{\"u}ller, Jonas and Saini, Harry and Levi, Yam and Lorenz, Dominik and Sauer, Axel and Boesel, Frederic and others},
  booktitle={Forty-first international conference on machine learning},
  year={2024}
}

@article{teng2024dim,
  title={Dim: Diffusion mamba for efficient high-resolution image synthesis},
  author={Teng, Yao and Wu, Yue and Shi, Han and Ning, Xuefei and Dai, Guohao and Wang, Yu and Li, Zhenguo and Liu, Xihui},
  journal={arXiv preprint arXiv:2405.14224},
  year={2024}
}

@inproceedings{yan2024diffusion,
  title={Diffusion models without attention},
  author={Yan, Jing Nathan and Gu, Jiatao and Rush, Alexander M},
  booktitle={2024 IEEE/CVF Conference on Computer Vision and Pattern Recognition (CVPR)},
  pages={8239--8249},
  year={2024},
  organization={IEEE}
}

@article{dhariwal2021diffusion,
  title={Diffusion models beat gans on image synthesis},
  author={Dhariwal, Prafulla and Nichol, Alexander},
  journal={Advances in neural information processing systems},
  volume={34},
  pages={8780--8794},
  year={2021}
}

@inproceedings{rombach2022high,
  title={High-resolution image synthesis with latent diffusion models},
  author={Rombach, Robin and Blattmann, Andreas and Lorenz, Dominik and Esser, Patrick and Ommer, Bj{\"o}rn},
  booktitle={2022 IEEE/CVF conference on computer vision and pattern recognition (CVPR)},
  pages={10674--10685},
  year={2022},
  organization={ieee}
}

@inproceedings{hoogeboom2023simple,
  title={simple diffusion: End-to-end diffusion for high resolution images},
  author={Hoogeboom, Emiel and Heek, Jonathan and Salimans, Tim},
  booktitle={International Conference on Machine Learning},
  pages={13213--13232},
  year={2023},
  organization={PMLR}
}

@inproceedings{ma2024sit,
  title={Sit: Exploring flow and diffusion-based generative models with scalable interpolant transformers},
  author={Ma, Nanye and Goldstein, Mark and Albergo, Michael S and Boffi, Nicholas M and Vanden-Eijnden, Eric and Xie, Saining},
  booktitle={European Conference on Computer Vision},
  pages={23--40},
  year={2024},
  organization={Springer}
}

@article{grafting,
  title={Exploring diffusion transformer designs via grafting},
  author={Chandrasegaran, Keshigeyan and Poli, Michael and Fu, Dan and Kim, Dongjun and Hadzic, Lea M and Li, Manling and Gupta, Agrim and Massaroli, Stefano and Mirhoseini, Azalia and Niebles, Juan Carlos and others},
  journal={Advances in Neural Information Processing Systems},
  volume={38},
  pages={17816--17847},
  year={2026}
}

@article{hu2024ella,
  title={Ella: Equip diffusion models with llm for enhanced semantic alignment},
  author={Hu, Xiwei and Wang, Rui and Fang, Yixiao and Fu, Bin and Cheng, Pei and Yu, Gang},
  journal={arXiv preprint arXiv:2403.05135},
  year={2024}
}

@article{ghosh2023geneval,
  title={Geneval: An object-focused framework for evaluating text-to-image alignment},
  author={Ghosh, Dhruba and Hajishirzi, Hannaneh and Schmidt, Ludwig},
  journal={Advances in Neural Information Processing Systems},
  volume={36},
  pages={52132--52152},
  year={2023}
}

@misc{lehduong2024fluxgenerated,
  author       = {{lehduong}},
  title        = {flux\_generated},
  howpublished = {\url{https://huggingface.co/datasets/lehduong/flux_generated}},
  note         = {Hugging Face dataset, accessed December 10, 2026}
}

@article{clear,
  title={Clear: Conv-like linearization revs pre-trained diffusion transformers up},
  author={Liu, Songhua and Tan, Zhenxiong and Wang, Xinchao},
  journal={Advances in Neural Information Processing Systems},
  volume={38},
  pages={154623--154657},
  year={2026}
}

@article{cdm,
  title={Cascaded diffusion models for high fidelity image generation},
  author={Ho, Jonathan and Saharia, Chitwan and Chan, William and Fleet, David J and Norouzi, Mohammad and Salimans, Tim},
  journal={Journal of Machine Learning Research},
  volume={23},
  number={47},
  pages={1--33},
  year={2022}
}

@article{rin,
  title={Scalable adaptive computation for iterative generation},
  author={Jabri, Allan and Fleet, David and Chen, Ting},
  journal={arXiv preprint arXiv:2212.11972},
  year={2022}
}

@inproceedings{git,
  title={Maskgit: Masked generative image transformer},
  author={Chang, Huiwen and Zhang, Han and Jiang, Lu and Liu, Ce and Freeman, William T},
  booktitle={2022 IEEE/CVF Conference on Computer Vision and Pattern Recognition (CVPR)},
  pages={11305--11315},
  year={2022},
  organization={IEEE}
}

@inproceedings{dit,
  title={Scalable diffusion models with transformers},
  author={Peebles, William and Xie, Saining},
  booktitle={2023 IEEE/CVF International Conference on Computer Vision (ICCV)},
  pages={4172--4182},
  year={2023},
  organization={IEEE}
}

@article{fid,
  title={Gans trained by a two time-scale update rule converge to a local nash equilibrium},
  author={Heusel, Martin and Ramsauer, Hubert and Unterthiner, Thomas and Nessler, Bernhard and Hochreiter, Sepp},
  journal={Advances in neural information processing systems},
  volume={30},
  year={2017}
}

@article{IS,
  title={Improved techniques for training gans},
  author={Salimans, Tim and Goodfellow, Ian and Zaremba, Wojciech and Cheung, Vicki and Radford, Alec and Chen, Xi},
  journal={Advances in neural information processing systems},
  volume={29},
  year={2016}
}

@article{mohawk,
  title={Transformers to ssms: Distilling quadratic knowledge to subquadratic models},
  author={Bick, Aviv and Li, Kevin Y and Xing, Eric P and Kolter, J Zico and Gu, Albert},
  journal={Advances in neural information processing systems},
  volume={37},
  pages={31788--31812},
  year={2024}
}

@inproceedings{cswin,
  title={Cswin transformer: A general vision transformer backbone with cross-shaped windows},
  author={Dong, Xiaoyi and Bao, Jianmin and Chen, Dongdong and Zhang, Weiming and Yu, Nenghai and Yuan, Lu and Chen, Dong and Guo, Baining},
  booktitle={2022 IEEE/CVF Conference on Computer Vision and Pattern Recognition (CVPR)},
  pages={12114--12124},
  year={2022},
  organization={IEEE}
}

@article{qin2026copy,
  title={Copy the Same, Distill the Difference: Initializing Linear Vision Transformers},
  author={Qin, Huaiyuan and Yang, Muli and Goenawan, Gabriel James and Huang, Shiqi and Chong, Min Kass and Wiratama, Wahyu and Hu, Peng and Gong, Chen and Liu, Wu and Peng, Xi and Ho, Chun Jian and Zhu, Hongyuan},
  journal={arXiv preprint arXiv:2609.35745},
  year={2026}
}

@article{raje2026opal,
  title={On-Policy Attention Linearization},
  author={Raje, Arian and Nayak, Anupam and Fei, Anthony and Parthasarathy, Akaash and Abdelfattah, Mohamed and Joshi, Gauri},
  journal={arXiv preprint arXiv:2609.31947},
  year={2026}
}

@article{chen2016net2net,
  title={Net2net: Accelerating learning via knowledge transfer},
  author={Chen, Tianqi and Goodfellow, Ian and Shlens, Jonathon},
  journal={arXiv preprint arXiv:1511.05641},
  year={2015}
}

@inproceedings{chen2022bert2bert,
  title={bert2bert: Towards reusable pretrained language models},
  author={Chen, Cheng and Yin, Yichun and Shang, Lifeng and Jiang, Xin and Qin, Yujia and Wang, Fengyu and Wang, Zhi and Chen, Xiao and Liu, Zhiyuan and Liu, Qun},
  booktitle={Proceedings of the 60th Annual Meeting of the Association for Computational Linguistics (Volume 1: Long Papers)},
  pages={2134--2148},
  year={2022}
}

@article{
dinov2,
title={{DINO}v2: Learning Robust Visual Features without Supervision},
author={Maxime Oquab and Timoth{\'e}e Darcet and Th{\'e}o Moutakanni and Huy V. Vo and Marc Szafraniec and Vasil Khalidov and Pierre Fernandez and Daniel HAZIZA and Francisco Massa and Alaaeldin El-Nouby and Mido Assran and Nicolas Ballas and Wojciech Galuba and Russell Howes and Po-Yao Huang and Shang-Wen Li and Ishan Misra and Michael Rabbat and Vasu Sharma and Gabriel Synnaeve and Hu Xu and Herve Jegou and Julien Mairal and Patrick Labatut and Armand Joulin and Piotr Bojanowski},
journal={Transactions on Machine Learning Research},
issn={2835-8856},
year={2024},
url={https://openreview.net/forum?id=a68SUt6zFt},
note={Featured Certification}
}

@inproceedings{imagenetv2,
  title={Do imagenet classifiers generalize to imagenet?},
  author={Recht, Benjamin and Roelofs, Rebecca and Schmidt, Ludwig and Shankar, Vaishaal},
  booktitle={International conference on machine learning},
  pages={5389--5400},
  year={2019},
  organization={PMLR}
}

@inproceedings{deit3,
  title={Deit iii: Revenge of the vit},
  author={Touvron, Hugo and Cord, Matthieu and J{\'e}gou, Herv{\'e}},
  booktitle={European conference on computer vision},
  pages={516--533},
  year={2022},
  organization={Springer}
}

@article{clip,
  title={Learning transferable visual models from natural language supervision},
  author={Radford, A},
  journal={arXiv preprint arXiv:2103.00020},
  year={2021}
}

@inproceedings{siglip,
  title={Sigmoid loss for language image pre-training},
  author={Zhai, Xiaohua and Mustafa, Basil and Kolesnikov, Alexander and Beyer, Lucas},
  booktitle={2023 IEEE/CVF International Conference on Computer Vision (ICCV)},
  pages={11941--11952},
  year={2023},
  organization={IEEE}
}

@article{wang2024mamballama,
  title={The mamba in the llama: Distilling and accelerating hybrid models},
  author={Wang, Junxiong and Paliotta, Daniele and May, Avner and Rush, Alexander M and Dao, Tri},
  journal={Advances in Neural Information Processing Systems},
  volume={37},
  pages={62432--62457},
  year={2024}
}

@inproceedings{
mercat2024linearizing,
title={Linearizing Large Language Models},
author={Jean Mercat and Igor Vasiljevic and Sedrick Scott Keh and Kushal Arora and Achal Dave and Adrien Gaidon and Thomas Kollar},
booktitle={First Conference on Language Modeling},
year={2024},
url={https://openreview.net/forum?id=soGxskHGox}
}

@inproceedings{
goldstein2025radlads,
title={{RADLADS}: Rapid Attention Distillation to Linear Attention Decoders at Scale},
author={Daniel Goldstein and Eric Alcaide and Janna Lu and Eugene Cheah},
booktitle={Second Conference on Language Modeling},
year={2025},
url={https://openreview.net/forum?id=38GehGepDd}
}

@inproceedings{zhang2026lact,
  title={Test-time training done right},
  author={Zhang, Tianyuan and Bi, Sai and Hong, Yicong and Zhang, Kai and Luan, Fujun and Yang, Songlin and Sunkavalli, Kalyan and Freeman, William and Tan, Hao},
  booktitle={International Conference on Learning Representations},
  volume={2026},
  pages={157604--157638},
  year={2026}
}

@article{behrouz2024titans,
  title={Titans: Learning to memorize at test time},
  author={Behrouz, Ali and Zhong, Peilin and Mirrokni, Vahab},
  journal={Advances in Neural Information Processing Systems},
  volume={38},
  pages={113506--113543},
  year={2026}
}

@article{rajeswaran2019imaml,
  title={Meta-learning with implicit gradients},
  author={Rajeswaran, Aravind and Finn, Chelsea and Kakade, Sham M and Levine, Sergey},
  journal={Advances in neural information processing systems},
  volume={32},
  year={2019}
}

@article{li2026vitadala,
  title={ViT-AdaLA: Adapting Vision Transformers with Linear Attention},
  author={Li, Yifan and Yoon, Seunghyun and Lai, Viet Dac and Dernoncourt, Franck and Kuen, Jason and Kong, Yu and Bui, Trung},
  journal={arXiv preprint arXiv:2603.16063},
  year={2026}
}

@article{qin2026did,
  title={Did it in 87 minutes: A label-free softmax-to-linear adaptation of vision transformers for object detection},
  author={Qin, Huaiyuan and Goenawan, Gabriel James and Lin, Zihang and Yang, Muli and Zhu, Hongyuan},
  journal={arXiv preprint arXiv:2608.22368},
  year={2026}
}

@article{dinov3,
  title={Dinov3},
  author={Sim{\'e}oni, Oriane and Vo, Huy V and Seitzer, Maximilian and Baldassarre, Federico and Oquab, Maxime and Jose, Cijo and Khalidov, Vasil and Szafraniec, Marc and Yi, Seungeun and Ramamonjisoa, Micha{\"e}l and others},
  journal={arXiv preprint arXiv:2508.10104},
  year={2025}
}

@article{guo2026et,
  title={ET: Efficient Transfer from Softmax to Hybrid Attention},
  author={Guo, Guangfu and Lu, Xiaoqian and Pang, Linsey and Yao, Weiran and Chen, Haolin and Cheng, Long and Liu, Kunpeng},
  journal={arXiv preprint arXiv:2611.31770},
  year={2026}
}

@inproceedings{sun2020ttt,
  title={Test-time training with self-supervision for generalization under distribution shifts},
  author={Sun, Yu and Wang, Xiaolong and Liu, Zhuang and Miller, John and Efros, Alexei and Hardt, Moritz},
  booktitle={International conference on machine learning},
  pages={9229--9248},
  year={2020},
  organization={PMLR}
}

@inproceedings{schlag2021fwp,
  title={Linear transformers are secretly fast weight programmers},
  author={Schlag, Imanol and Irie, Kazuki and Schmidhuber, J{\"u}rgen},
  booktitle={International conference on machine learning},
  pages={9355--9366},
  year={2021},
  organization={PMLR}
}

@inproceedings{dalal2025oneminute,
  title={One-minute video generation with test-time training},
  author={Dalal, Karan and Koceja, Daniel and Xu, Jiarui and Zhao, Yue and Han, Shihao and Cheung, Ka Chun and Kautz, Jan and Choi, Yejin and Sun, Yu and Wang, Xiaolong},
  booktitle={2025 IEEE/CVF Conference on Computer Vision and Pattern Recognition (CVPR)},
  pages={17702--17711},
  year={2025},
  organization={IEEE}
}

@article{wang2025ttregression,
  title={Test-time regression: a unifying framework for designing sequence models with associative memory},
  author={Wang, Ke Alexander and Shi, Jiaxin and Fox, Emily B},
  journal={Journal of Machine Learning Research},
  volume={27},
  number={169},
  pages={1--41},
  year={2026}
}

@article{vim,
  title={Vision mamba: Efficient visual representation learning with bidirectional state space model},
  author={Zhu, Lianghui and Liao, Bencheng and Zhang, Qian and Wang, Xinlong and Liu, Wenyu and Wang, Xinggang},
  journal={arXiv preprint arXiv:2401.09417},
  year={2024}
}

@article{vmamba,
  title={Vmamba: Visual state space model},
  author={Liu, Yue and Tian, Yunjie and Zhao, Yuzhong and Yu, Hongtian and Xie, Lingxi and Wang, Yaowei and Ye, Qixiang and Jiao, Jianbin and Liu, Yunfan},
  journal={Advances in neural information processing systems},
  volume={37},
  pages={103031--103063},
  year={2024}
}

@inproceedings{flatten,
  title={Flatten transformer: Vision transformer using focused linear attention},
  author={Han, Dongchen and Pan, Xuran and Han, Yizeng and Song, Shiji and Huang, Gao},
  booktitle={2023 IEEE/CVF International Conference on Computer Vision (ICCV)},
  pages={5938--5948},
  year={2023},
  organization={IEEE}
}

@inproceedings{sana,
  title={SANA: Efficient high-resolution text-to-image synthesis with linear diffusion transformers},
  author={Xie, Enze and Chen, Junsong and Chen, Junyu and Cai, Han and Tang, Haotian and Lin, Yujun and Zhang, Zhekai and Li, Muyang and Zhu, Ligeng and Lu, Yao and others},
  booktitle={The Thirteenth International Conference on Learning Representations},
  year={2025}
}

@article{linfusion,
  title={Linfusion: 1 gpu, 1 minute, 16k image},
  author={Liu, Songhua and Yu, Weihao and Tan, Zhenxiong and Wang, Xinchao},
  journal={arXiv preprint arXiv:2409.02097},
  year={2024}
}

@inproceedings{dig,
  title={Dig: Scalable and efficient diffusion models with gated linear attention},
  author={Zhu, Lianghui and Huang, Zilong and Liao, Bencheng and Liew, Jun Hao and Yan, Hanshu and Feng, Jiashi and Wang, Xinggang},
  booktitle={2025 IEEE/CVF Conference on Computer Vision and Pattern Recognition (CVPR)},
  pages={7664--7674},
  year={2025},
  organization={IEEE}
}

@article{fitnets,
  title={Fitnets: hints for thin deep nets. arXiv preprint},
  author={Romero, Adriana and Ballas, Nicolas and Kahou, Samira Ebrahimi and Chassang, Antoine and Gatta, Carlo and Bengio, Yoshua},
  journal={arXiv preprint arXiv:1412.6550},
  year={2014}
}

@inproceedings{adaround,
  title={Up or down? adaptive rounding for post-training quantization},
  author={Nagel, Markus and Amjad, Rana Ali and Van Baalen, Mart and Louizos, Christos and Blankevoort, Tijmen},
  booktitle={International conference on machine learning},
  pages={7197--7206},
  year={2020},
  organization={PMLR}
}

@inproceedings{
brecq,
title={{\{}BRECQ{\}}: Pushing the Limit of Post-Training Quantization by Block Reconstruction},
author={Yuhang Li and Ruihao Gong and Xu Tan and Yang Yang and Peng Hu and Qi Zhang and Fengwei Yu and Wei Wang and Shi Gu},
booktitle={International Conference on Learning Representations},
year={2021},
url={https://openreview.net/forum?id=POWv6hDd9XH}
}

@inproceedings{
gptq,
title={{OPTQ}: Accurate Quantization for Generative Pre-trained Transformers},
author={Elias Frantar and Saleh Ashkboos and Torsten Hoefler and Dan Alistarh},
booktitle={The Eleventh International Conference on Learning Representations },
year={2023},
url={https://openreview.net/forum?id=tcbBPnfwxS}
}

@inproceedings{trockman2023mimetic,
  title={Mimetic initialization of self-attention layers},
  author={Trockman, Asher and Kolter, J Zico},
  booktitle={International Conference on Machine Learning},
  pages={34456--34468},
  year={2023},
  organization={PMLR}
}

@inproceedings{xu2024weightselection,
  title={Initializing models with larger ones},
  author={Xu, Zhiqiu and Chen, Yanjie and Vishniakov, Kirill and Yin, Yida and Shen, Zhiqiang and Liu, Lingjie and Liu, Zhuang and others},
  booktitle={International Conference on Learning Representations},
  volume={2024},
  pages={14336--14351},
  year={2024}
}

@inproceedings{
wang2023ligo,
title={Learning to Grow Pretrained Models for Efficient Transformer Training},
author={Peihao Wang and Rameswar Panda and Lucas Torroba Hennigen and Philip Greengard and Leonid Karlinsky and Rogerio Feris and David Daniel Cox and Zhangyang Wang and Yoon Kim},
booktitle={The Eleventh International Conference on Learning Representations },
year={2023},
url={https://openreview.net/forum?id=cDYRS5iZ16f}
}

@inproceedings{kasai2021t2r,
  title={Finetuning pretrained transformers into rnns},
  author={Kasai, Jungo and Peng, Hao and Zhang, Yizhe and Yogatama, Dani and Ilharco, Gabriel and Pappas, Nikolaos and Mao, Yi and Chen, Weizhu and Smith, Noah A},
  booktitle={Proceedings of the 2021 conference on empirical methods in natural language processing},
  pages={10630--10643},
  year={2021}
}

@article{adam,
  title={Adam: A method for stochastic optimization},
  author={Kingma, Diederik P and Ba, Jimmy},
  journal={arXiv preprint arXiv:1412.6980},
  year={2014}
}

@inproceedings{cheng2022mask2former,
  title={Masked-attention mask transformer for universal image segmentation},
  author={Cheng, Bowen and Misra, Ishan and Schwing, Alexander G and Kirillov, Alexander and Girdhar, Rohit},
  booktitle={2022 IEEE/CVF Conference on Computer Vision and Pattern Recognition (CVPR)},
  pages={1280--1289},
  year={2022},
  organization={IEEE}
}

@inproceedings{zhou2017ade20k,
  title={Scene parsing through ade20k dataset},
  author={Zhou, Bolei and Zhao, Hang and Puig, Xavier and Fidler, Sanja and Barriuso, Adela and Torralba, Antonio},
  booktitle={2017 IEEE conference on computer vision and pattern recognition (CVPR)},
  pages={5122--5130},
  year={2017},
  organization={IEEE}
}

@inproceedings{hendrycks2021imagenetr,
  title={The many faces of robustness: A critical analysis of out-of-distribution generalization},
  author={Hendrycks, Dan and Basart, Steven and Mu, Norman and Kadavath, Saurav and Wang, Frank and Dorundo, Evan and Desai, Rahul and Zhu, Tyler and Parajuli, Samyak and Guo, Mike and others},
  booktitle={2021 IEEE/CVF International Conference on Computer Vision (ICCV)},
  pages={8320--8329},
  year={2021},
  organization={IEEE}
}

@article{wang2019sketch,
  title={Learning robust global representations by penalizing local predictive power},
  author={Wang, Haohan and Ge, Songwei and Lipton, Zachary and Xing, Eric P},
  journal={Advances in neural information processing systems},
  volume={32},
  year={2019}
}

@article{cabon2020vkitti2,
  title={Virtual kitti 2},
  author={Cabon, Yohann and Murray, Naila and Humenberger, Martin},
  journal={arXiv preprint arXiv:2001.10773},
  year={2020}
}

@article{guo2026deltaflow,
  title={Deltaflow: Noise-adaptive bidirectional gated delta networks for embedded language flows},
  author={Guo, Guangfu and Lu, Xiaoqian and Pang, Linsey and Yao, Weiran and Chen, Haolin and Liu, Kunpeng and Cheng, Long},
  journal={arXiv preprint arXiv:2608.01240},
  year={2026}
}

@article{guo2026visual,
  title={Visual representation and history modeling for navigation world models},
  author={Guo, Guangfu and Lu, Xiaoqian and Liu, Rui and Chen, Yutong and Liu, Kunpeng and Cheng, Long},
  journal={arXiv preprint arXiv:2609.29555},
  year={2026}
}

@article{guo2026rangeswa,
  title={RangeSWA: Training-Free Length Extrapolation for Continuous Diffusion Language Models},
  author={Guo, Guangfu and Lu, Xiaoqian and Pang, Linsey and Yao, Weiran and Chen, Haolin and Cheng, Long and Liu, Kunpeng},
  journal={arXiv preprint arXiv:2610.42084},
  year={2026}
}
\bibliographystyle{icml2027}

\newpage
\appendix
\onecolumn
\raggedbottom
\setlength{\textfloatsep}{12pt plus 2pt minus 2pt}
\setlength{\intextsep}{10pt plus 2pt minus 2pt}

\section{Method Details}
\label{app:theory}
\subsection{Degenerate SwiGLU Initialization}
Consider the TTT inner model $f_W$, excluding the surrounding locality modules. For a fixed query $q$, its dependence on the keys and values is introduced through the updated weights $W'$; with $\eta=0$, the output $f_W(q)$ depends on $q$ alone.
\begin{proposition}[Degenerate SwiGLU update]
\label{prop:dead}
Consider the SwiGLU inner model of \cref{eq:swiglu} with the dot-product inner loss of \cref{eq:inner} and a single gradient update. If $W_3=0$, then $\nabla_{W_1}\mathcal{L}_{\mathrm{inner}}=\nabla_{W_2}\mathcal{L}_{\mathrm{inner}}=0$ for all keys and values, the update of \cref{eq:ttt} changes only $W_3$, and
\begin{equation}
  f_{W'}(q)=\eta\sum_{i=1}^{N} (q^\top\tilde k_i)\,\big[\phi(q)\odot\phi(\tilde k_i)\odot (v_iW_2^\top)\big]W_2,\qquad \phi(x)=\mathrm{SiLU}(xW_1),
  \label{eq:dead}
\end{equation}
a linear-attention form in which $W_1$ and $W_2$ remain fixed during the inner update.
\end{proposition}
\begin{proof}
Write $a(x)=\mathrm{SiLU}(xW_1)$ and $b(x)=xW_3$, so that $f_W(x)=(a\odot b)W_2$. For one key--value pair,
\begin{equation*}
  \frac{\partial(-f_W(\tilde k)^\top v)}{\partial W_2}=-(a\odot b)^\top v,\qquad
  \frac{\partial(-f_W(\tilde k)^\top v)}{\partial W_1}=-\tilde k^\top\big((vW_2^\top)\odot b\odot\mathrm{SiLU}'(\tilde kW_1)\big),
\end{equation*}
and both carry the factor $b=\tilde kW_3=0$. The remaining gradient is
\begin{equation*}
  \nabla_{W_3}\mathcal{L}_{\mathrm{inner}}=-\sum_i\tilde k_i^\top\big(a(\tilde k_i)\odot v_iW_2^\top\big),
\end{equation*}
so $W_3'=\eta\sum_i\tilde k_i^\top\big(\phi(\tilde k_i)\odot v_iW_2^\top\big)$, $W_1'=W_1$ and $W_2'=W_2$. Substituting into $f_{W'}(q)=\big(\phi(q)\odot qW_3'\big)W_2$ gives \cref{eq:dead}.
\end{proof}

\subsection{Differentiation through the Inner Update}
The alignment loss of \cref{eq:fit} depends on $\theta_\ell$ through $W'$, and $W'$ depends on $\theta_\ell$ through the inner gradient of \cref{eq:ttt}.
Writing the inner gradient as $g(W,\tilde K,V)=\nabla_W\mathcal{L}_{\mathrm{inner}}$, where the keys and values are produced by the inherited projections, the adaptation term of \cref{eq:dwprime} splits into
\begin{equation}
  \frac{d g}{d\theta_\ell}=\nabla^2_{WW}\mathcal{L}_{\mathrm{inner}}\,\frac{dW}{d\theta_\ell}+\frac{\partial g}{\partial \tilde K}\frac{d\tilde K}{d\theta_\ell}+\frac{\partial g}{\partial V}\frac{dV}{d\theta_\ell}.
  \label{eq:adapt_split}
\end{equation}
The first term captures the dependence of the inner gradient on $W$, and the remaining terms capture its dependence on the keys and values and hence on $W_K$ and $W_V$.
During backpropagation, these terms are evaluated as vector--Jacobian products: automatic differentiation keeps the graph of the inner gradient and computes the required second-order products without materializing the Hessian.
The first-order variant detaches the inner gradient and keeps only the direct term.
Because each layer is fitted from teacher inputs, the second-order computation is confined to one layer.
\Cref{eq:dwprime} assumes a fixed inner learning rate; when $\eta$ is learnable, as for one candidate in \cref{app:search}, the exact gradient contains the additional term $-g\,d\eta/d\theta_\ell$.

\subsection{Calibration Algorithm}
\noindent
\begin{minipage}[t]{0.52\textwidth}
\vspace{0pt}
\begin{algorithm}[H]
\caption{\ETf{} layer-wise calibration}
\label{alg:et5}
\renewcommand{\algorithmicrequire}{\textbf{Input:}}
\renewcommand{\algorithmicensure}{\textbf{Output:}}
\begin{algorithmic}[1]
\REQUIRE teacher $\{A_\ell\}_{\ell=1}^{L}$, TTT layers $\{T_\ell(\cdot;\theta_\ell)\}$, images $\mathcal{D}$
\ENSURE calibrated $\{\theta_\ell\}_{\ell=1}^{L}$
\STATE $\mathcal{C}_\ell\leftarrow\{(X_\ell,A_\ell(X_\ell))\}_{\mathcal{D}}$ for each $\ell$ \hfill$\triangleright$\,\eqref{eq:cache}
\FOR{each layer $\ell$}
\STATE copy $\{W_Q,W_K,W_V,W_O\}_\ell$; initialize $\theta_{\mathrm{new},\ell}$
\FOR{$s=1,\dots,S$}
\STATE sample a mini-batch $(X,Y)\sim\mathcal{C}_\ell$
\STATE compute $Q,\widetilde K,V$ from $X$ with the current $\theta_\ell$
\STATE $W'\leftarrow W-\eta\nabla_W\mathcal{L}_{\mathrm{inner}}(W;\widetilde K,V)$ \hfill$\triangleright$\,\eqref{eq:ttt}
\STATE $\mathcal{L}_\ell\leftarrow\|T_\ell(X;\theta_\ell)-Y\|_F^2/\|Y\|_F^2$ over the mini-batch
\STATE $\theta_\ell\leftarrow\operatorname{Adam}\big(\theta_\ell,\,d\mathcal{L}_\ell/d\theta_\ell\big)$ \hfill$\triangleright$\,\eqref{eq:dwprime}
\ENDFOR
\ENDFOR
\STATE assemble the converted model
\end{algorithmic}
\end{algorithm}
\end{minipage}\hfill
\begin{minipage}[t]{0.44\textwidth}
\vspace{2pt}
The teacher activations remain in host memory during fitting.
We transfer one mini-batch to the GPU at a time and prefetch the next on a separate CUDA stream.
Since every layer receives the teacher's input rather than the output of the converted layers below it, the layers can be fitted sequentially on one GPU or in parallel on several, and are then assembled with the remaining pretrained weights.
\end{minipage}

\section{Experimental Setup}
\label{app:setup}
\subsection{Models and Datasets}
\Cref{tab:tasks} lists the converted models and benchmarks.
The students are the official \Tf{}-T, which uses a TTT layer and global average pooling (GAP), and its variant \Tfp{}-T, which adds NAT5.
The DeiT-T teacher is the GAP checkpoint of \Tf{}, and the DeiT-S and DeiT-B teachers are the public class-token (CLS) checkpoints~\cite{deit}.
All ImageNet subsets in \cref{tab:splits} are drawn from the training split by one seeded sampler, so subsets of different sizes share a prefix; all are disjoint from dev1000.
We refer to the calibrated model before end-to-end fine-tuning as the zero-epoch model.
We use dev1000 for hyperparameter and fine-tuning recipe selection, and held-out training images for alignment error and for screening new architectures by KL divergence.
Classification accuracy is reported on the ImageNet validation set; the ranking of existing \Tf{} variants in \cref{app:arch} also uses zero-epoch validation accuracy, matching the top-1 reported in the design tables of \Tf{}.
Classification fits use 32-bit floating point (FP32) with TensorFloat-32 (TF32) disabled, and the 5-epoch fine-tuning uses 16-bit floating point (FP16) mixed precision as in the official \Tf{} code.
DiT uses FP32 with TF32, and the SD3.5 fits use FP32.

\begin{table}[H]
\small
\centering
\caption{ImageNet training-set splits used for calibration, selection and diagnostics.}
\label{tab:splits}
\begin{tabular}{lrl}
\toprule
Split & Images & Purpose \\
\midrule
Calibration & 8{,}192 & default layer-wise fitting \\
Development (dev1000) & 1{,}000 & hyperparameter and recipe selection \\
Held-out diagnostics & 128 & alignment error (images 8{,}193--8{,}320 of the sampler) \\
Architecture calibration & 1{,}024 & candidate fitting (first 1{,}024 calibration images) \\
Architecture held-out & 1{,}024 & candidate KL (calibration images 1{,}025--2{,}048) \\
Validation & 50{,}000 & final evaluation \\
\bottomrule
\end{tabular}
\end{table}

\begin{table}[H]
\small
\centering
\caption{Tasks, converted models and benchmarks.}
\label{tab:tasks}
\setlength{\tabcolsep}{3pt}
{%
\begin{tabular}{lll}
\toprule
Task & Models & Benchmark (metric) \\
\midrule
Classification & DeiT-T/S/B $\to$ \Tf{}, \Tfp{} & ImageNet-1K (top-1) \\
Larger teachers & DeiT-III-L, DINOv2-L, CLIP-L, & ImageNet-1K, ImageNetV2 \\
 & SigLIP-L, DeiT-B@$384^2$, DINOv3-7B & (top-1, zero-shot, 1-NN) \\
Segmentation & Mask2Former backbones & ADE20K (mIoU) \\
Class-conditional generation & DiT-XL/2 $\to$ DiT$^5$ & ImageNet $256^2$ / $512^2$ (FID, IS) \\
Text-to-image generation & SD3.5-Medium $\to$ SD3.5-\Tf{} & DPG-Bench, GenEval \\
\bottomrule
\end{tabular}}
\end{table}

DiT samples use 250 denoising diffusion probabilistic model (DDPM) steps with classifier-free guidance 1.5.
FID and IS use the evaluator and reference batch of \citet{dhariwal2021diffusion}.
SD3.5 follows SD3.5-\Tf{} at $1024{\times}1024$ with 28 steps, guidance 3.5 and four images per prompt for the 553 GenEval and 1{,}065 DPG-Bench prompts.
All rows of \cref{tab:dit_zero,tab:dit_zero_full} follow the same DiT protocol with FP32 sampling and TF32, using the reference batch at the matching resolution.
Within a resolution, all arms share the sample and label seeds, so the comparisons are paired.
FID on 10K samples is systematically higher than on 50K samples, and the $256^2$ teacher scores 4.75 here against 2.27 in \cref{tab:dit_main_results}.
Random initialization produces only noise at both resolutions, with an FID on 1K samples of 271.8 at $256^2$ and 358.1 at $512^2$.

\subsection{Calibration Configurations}
\label{app:fit}
\Cref{tab:fit_hyper} lists the default fitting settings.
The loss is the relative mean squared error (MSE) of \cref{eq:fit}, with numerator and denominator summed over the mini-batch, and mini-batches are drawn with replacement.
All fits update the new TTT parameters together with the inherited projections $W_Q,W_K,W_V,W_O$.
Adam uses $\beta=(0.9,0.999)$, $\epsilon=10^{-8}$ and no weight decay.
Before the fit, $W_1,W_2,W_3$ are drawn from a truncated normal distribution with standard deviation 0.02 and the depth-wise convolutions use the default PyTorch initialization, as in \Tf{}.
The classification inner step is fixed: following \Tf{}, the inner loss is scaled by $1/(N\sqrt{d})$ and $\eta=1$.
The teacher runs once over the calibration images, and each layer is fitted independently from its cached inputs and attention outputs as in \cref{alg:et5}.
The scaled DiT fit and the 12{,}000-step SD3.5 fit are described in \cref{app:gen_scale,app:sd35_calib}.
CLIP-L with \Tf{}, DINOv2-L with \Tfp{}, the SigLIP-L segmentation backbone with \Tfp{} and the 896-image and 12{,}000-step SD3.5 fits are fitted with the gradient norm clipped at 1.0.

\begin{table}[H]
\small
\centering
\caption{Default \ETf{} calibration configurations for DeiT-T, DiT-XL/2 and SD3.5-Medium. Time includes teacher activation extraction and layer-wise fitting on one GPU; the DeiT-T time keeps the activations on the GPU.}
\label{tab:fit_hyper}\label{tab:gen_hyper}
\setlength{\tabcolsep}{3pt}
{%
\begin{tabular}{lccc}
\toprule
 & DeiT-T & DiT$^5$-XL/2 & SD3.5-\Tf{} \\
\midrule
Fitted modules & 12 layers & 28 blocks & 18 attention modules \\
Fitted parameters & new + $W_{Q,K,V,O}$ & new + $W_{Q,K,V,O}$ & new + $W_{Q,K,V,O}$ \\
Calibration images & 8{,}192 & 512 & 112 / 896 \\
Timesteps per image & -- & 2 & 2 \\
Steps per module & 30{,}000 & 3{,}000 & 3{,}000 \\
Batch size & 32 & 32 & 8 \\
Optimizer & Adam & Adam & Adam \\
Learning rate (new / inherited) & $10^{-3}$ / $10^{-4}$ & $10^{-3}$ / $10^{-4}$ & $10^{-3}$ / $10^{-4}$ \\
Schedule & 5\% warmup, cosine to 1\% & 5\% warmup, cosine & 5\% warmup, cosine \\
Loss & relative MSE & relative MSE & relative MSE \\
Precision & FP32, TF32 off & FP32 & FP32 \\
Time & 948 / 1{,}554\,s (\Tf{} / \Tfp{}-T), H200 & 2{,}289\,s, A100 & 3{,}705 / 8{,}293\,s, H100 \\
\bottomrule
\end{tabular}}
\end{table}

\subsection{Fine-Tuning Configurations}
\Cref{tab:cls_hyper} compares our recipe with that of \Tf{}.
We retain the optimizer and cosine schedule of \Tf{} and scale the warmup to each fine-tuning budget.
Each fine-tuning budget starts independently from the corresponding initialized checkpoint.
The base learning-rate multiplier $m$ is selected on dev1000 using one-epoch runs from random initialization, which gives $m=2$ for full fine-tuning of \Tf{}-T, $m=4$ for \Tfp{}-T and $m=1$ for LoRA.
Classification LoRA uses rank 8 with scale 1 and no dropout on the query--key--value, output and multilayer perceptron projections of every block; their base weights are frozen, and the new TTT parameters and the remaining inherited tensors are trained, so we refer to it as LoRA with trainable TTT parameters.
Fine-tuning adds logit KD from the teacher, as described in \cref{sec:ready}.
The 5-epoch main results use FP16 automatic mixed precision as in the official code, and the extended schedules of \cref{fig:epochs} and \cref{app:abl_opt} use FP32.
With the official recipe, our random-start \Tf{}-T reaches 71.33\% after 30 epochs, against 71.19\% in \Tf{}.

\begin{table}[H]
\small
\centering
\caption{Fine-tuning hyper-parameters for image classification on ImageNet-1K, comparing the \Tf{} recipe with ours. $m$ is the base-learning-rate multiplier.}
\label{tab:cls_hyper}
\setlength{\tabcolsep}{4pt}
{%
\begin{tabular}{lcc}
\toprule
Hyper-parameter & \Tf{}~\cite{t5paper} & Ours \\
\midrule
Optimizer & AdamW & AdamW \\
Base learning rate & $2\times10^{-5}$ & $2\times10^{-5}\cdot m$ per 512 images \\
Batch size & -- & 2{,}048 \\
Weight decay & $10^{-8}$ & $10^{-8}$ \\
Epochs & 30 & $E\in\{1,2,3,5,10,20,30\}$ \\
Schedule & cosine & cosine \\
Warmup & 5 epochs & $E/6$ \\
Warmup / minimum learning rate & $2\times10^{-8}$ / $2\times10^{-7}$ & same \\
New-parameter multiplier & $20\times$ & $20\times$ \\
Drop path & 0.0 & 0.0 \\
Distillation & none & KL$(p_t\|p_s)$, $T{=}1$, weight 1 \\
Precision & FP16 & FP16 (5 ep) / FP32 (others) \\
LoRA rank & -- & 8 \\
\bottomrule
\end{tabular}}
\end{table}

For DiT, both initializations follow the recipe of \Tf{} with AdamW~\cite{adamw}, a learning rate of $10^{-4}$ that is doubled for the TTT parameters, batch size 128, EMA decay 0.9999, FP32 with TF32, and one epoch of 10{,}001 steps.
The LoRA runs of \cref{tab:dit_zero} train rank-8 adapters with scale 1 on the 72 inherited attention and multilayer perceptron matrices together with the new TTT parameters, and keep an EMA of the trainable tensors.
For SD3.5, LoRA uses rank 8 with scale 1 and no dropout on every inherited linear layer of the attention and feed-forward modules, trains the new TTT parameters, and runs 800 steps of AdamW with learning rate $10^{-5}$ and batch 64.

\subsection{Cost and Inference Measurements}
\label{app:cost}
We measure conversion cost as the sum of teacher activation extraction, layer-wise calibration and subsequent fine-tuning,
\begin{equation}
  C_{\mathrm{conversion}}=C_{\mathrm{capture}}+C_{\mathrm{calibration}}+C_{\mathrm{fine\text{-}tuning}},
\end{equation}
where the first two terms are zero for random initialization and the last is zero for the zero-epoch models.
GPU time and peak memory are recorded separately for each stage on the specified hardware, and GPU-hours are compared only within a task and GPU type.
Inference MACs are reported following \Tf{}, while training FLOPs count two operations per multiply--accumulate with the PyTorch FLOP counter.
For SD3.5, conversion cost also includes image and caption encoding and excludes data loading and checkpoint saving.
Because the teacher activations are kept in host memory, low GPU memory does not imply a low overall memory footprint: the \Tf{}-T cache occupies 29.6\,GB of host memory, and the 896-image SD3.5 calibration peaks at 332\,GiB of host memory.
Denoising latency is measured separately from the conversion cost on one H200 GPU with 28 sampling steps and classifier-free guidance at batch 1, counting only denoising as in \Tf{}.

\section{Additional Image Classification Results}
\label{app:ext}\label{app:cls}
\subsection{Results across Fine-Tuning Seeds}
\Cref{tab:cls_seeds} repeats the 5-epoch runs of \cref{tab:cls} with different fine-tuning seeds.

\begin{table}[H]
\centering
\small
\caption{ImageNet-1K top-1 accuracy after five epochs of fine-tuning with KD, reported as mean $\pm$ standard deviation over the indicated numbers of fine-tuning seeds. Seed 0 is reported in \cref{tab:cls}.}
\label{tab:cls_seeds}
\setlength{\tabcolsep}{4pt}
\begin{tabular}{lccc}
\toprule
Model & Seeds (Random / \ETf{}) & Random + KD & \cellcolor{oursbg}\ETf{} \\
\midrule
\Tf{}-T & 3 / 3 & 69.87{\scriptsize$\pm$0.11} & \cellcolor{oursbg}71.11{\scriptsize$\pm$0.02} \\
\Tfp{}-T & 3 / 3 & 71.25{\scriptsize$\pm$0.02} & \cellcolor{oursbgB}71.61{\scriptsize$\pm$0.04} \\
\Tf{}-T + LePE7 & -- / 3 & -- & \cellcolor{oursbg}71.43{\scriptsize$\pm$0.07} \\
\Tf{}-S & 3 / 3 & 77.66{\scriptsize$\pm$0.05} & \cellcolor{oursbg}78.94{\scriptsize$\pm$0.05} \\
\Tfp{}-S & 3 / 3 & 78.70{\scriptsize$\pm$0.02} & \cellcolor{oursbgB}79.04{\scriptsize$\pm$0.04} \\
\Tf{}-B & 3 / 2 & 80.15{\scriptsize$\pm$0.09} & \cellcolor{oursbg}81.09{\scriptsize$\pm$0.09} \\
\Tfp{}-B & 3 / 2 & 80.93{\scriptsize$\pm$0.08} & \cellcolor{oursbgB}81.22{\scriptsize$\pm$0.03} \\
\bottomrule
\end{tabular}
\end{table}

\paragraph{Calibration seeds.}
We repeat the calibration of 8{,}192 images and 30{,}000 steps per layer with two more seeds, which change the initialization of the new parameters, the calibration images and the minibatch order.
Over three seeds, the zero-epoch accuracy is $70.37\pm0.03$\% for \Tf{}-T and $71.27\pm0.04$\% for \Tfp{}-T.

\subsection{Extended Fine-Tuning Budgets}
With the same FP16 KD recipe, random initialization reaches 70.74\% after 10 epochs, 71.08\% after 15, 71.51\% after 20 and 71.85\% after 30 epochs. It first exceeds the 5-epoch \ETf{} accuracy of 71.12\% between 15 and 20 epochs.

\section{Generalization across Models and Tasks}
\label{app:general}
\subsection{Calibration of Larger Vision Backbones}
\label{app:dinov3}
We convert DeiT-III-L, DINOv2-L, CLIP-L, SigLIP-L and DeiT-B at $384^2$ with the default protocol, using the same 8{,}192 unlabeled ImageNet images for every teacher (\cref{tab:general}).

The 6.7B-parameter DINOv3-7B is fitted with 3{,}000 steps per layer on 2{,}048 of the calibration images, which takes 2.2 H100 GPU-hours with 61\,GB peak memory for \Tf{} and 3.3 GPU-hours with 63\,GB for \Tfp{}.
Its accuracy is cosine 1-nearest-neighbor (1-NN) classification of the CLS feature on 1{,}000 ImageNetV2 images, using one training image per class.
\Cref{tab:dinov3} also reports how often the converted model gives the same 1-NN prediction as the teacher and the cosine similarity of their CLS features.

\begin{table}[H]
\small
\centering
\caption{DINOv3-7B converted without fine-tuning, evaluated on 1{,}000 ImageNetV2 images.}
\label{tab:dinov3}
\begin{tabular}{lccc}
\toprule
Model & 1-NN accuracy & Prediction agreement & CLS cosine similarity \\
\midrule
\rowcolor{teacherbg}Softmax & 60.30 & -- & -- \\
\rowcolor{oursbg}\ETf{} & 59.60 & 89.9\% & 0.93 \\
\rowcolor{oursbg}\ETfp{} & 61.10 & 94.5\% & 0.97 \\
\bottomrule
\end{tabular}
\end{table}

\subsection{Semantic Segmentation}
We replace the backbones of three pretrained Mask2Former models with their calibrated TTT counterparts, keeping the segmentation heads and all other modules unchanged (\cref{tab:general}).
\ETf{} fits on 2{,}048 unlabeled ADE20K training images, and evaluation uses the 2{,}000 validation images with single-scale sliding windows of $512{\times}512$ and stride 341.

\subsection{Calibration Distribution and Resolution}
\label{app:calib_shift}
We vary the source and resolution of the calibration images for \Tf{}-T while keeping the number of images fixed at 8{,}192 (\cref{tab:calib_shift}).
Scene images from ADE20K~\cite{zhou2017ade20k} and images generated by Flux stay within 0.63 points of ImageNet calibration at $224^2$, and calibrating at $160^2$ or $320^2$ stays within 1.64 points.
Narrow-domain driving frames from Virtual KITTI 2 lose 3.81 points, and Gaussian noise yields substantially lower accuracy across all evaluation sets.
The teacher row, evaluated with the same pipeline, gives the reference for each benchmark.

\begin{table}[H]
\small
\centering
\caption{Effect of calibration data and resolution on zero-epoch \Tf{}-T. All runs use 8{,}192 calibration images. Alignment error is measured on 128 held-out ImageNet training images. Classification is evaluated at $224{\times}224$ unless otherwise specified; val: ImageNet-1K, V2: ImageNetV2~\cite{imagenetv2}, R: ImageNet-R~\cite{hendrycks2021imagenetr}, Sketch: ImageNet-Sketch~\cite{wang2019sketch}.}
\label{tab:calib_shift}
\setlength{\tabcolsep}{4pt}
\begin{tabular}{lccccccc}
\toprule
Calibration source & Res. & Error$\downarrow$ & val $224^2$ & val $384^2$ & V2 & R & Sketch \\
\midrule
\rowcolor{teacherbg}Softmax teacher & -- & -- & 72.18 & 69.41 & 60.13 & 31.60 & 18.84 \\
\midrule
\rowcolor{oursbg}ImageNet & $224^2$ & \textbf{0.036} & \textbf{70.41} & \textbf{67.99} & \textbf{57.88} & \textbf{29.07} & 17.23 \\
ADE20K & $224^2$ & 0.046 & 69.78 & 67.37 & 57.46 & 28.18 & 16.57 \\
Flux-generated & $224^2$ & 0.043 & 69.81 & 67.57 & 57.49 & 28.83 & 16.60 \\
Virtual KITTI 2 & $224^2$ & 0.094 & 66.60 & 63.10 & 54.70 & 25.91 & 14.75 \\
Gaussian noise & $224^2$ & 0.619 & 26.50 & 16.94 & 19.39 & 8.03 & 2.20 \\
ImageNet & $160^2$ & 0.041 & 68.77 & 67.01 & 56.30 & 26.92 & 15.50 \\
ImageNet & $320^2$ & 0.040 & 69.77 & 67.13 & 57.21 & 29.04 & \textbf{17.57} \\
\bottomrule
\end{tabular}
\end{table}

\section{Additional Class-Conditional Generation Results}
\label{app:dit}
\subsection{DiT Calibration and Evaluation}
\label{app:gen}
For DiT, each TTT block is fitted to the teacher's attention output using the modulated hidden states as input.
The default calibration set contains 512 ImageNet training latents.
Each latent is evaluated at two timesteps, sampled from $[0,500)$ and $[500,1000)$, with both the class label and the null label, yielding 2{,}048 calibration samples.
We optimize the new TTT parameters together with the inherited attention projections.
\Cref{tab:dit_full} extends \cref{tab:dit_main_results} with the state-space, U-Net and Transformer generators compared by \Tf{}.

\begin{table}[H]
\small
\centering
\caption{Extended comparison of class-conditional image generation methods on ImageNet at $256{\times}256$, including all baselines compared by \Tf{}. Columns follow \cref{tab:dit_main_results}.}
\label{tab:dit_full}
{%
\begin{tabular}{lcccccc}
\toprule
Model & Epochs & FT-Ratio & FID$\downarrow$ & IS$\uparrow$ & Replace & Distill \\
\midrule
DiM-L~\cite{teng2024dim} & - & - & 2.64 & - & - & - \\
DiM-H~\cite{teng2024dim} & - & - & 2.40 & - & - & - \\
DiffuSSM-XL-G~\cite{yan2024diffusion} & - & - & 2.28 & 259.1 & - & - \\
\midrule
ADM~\cite{dhariwal2021diffusion} & - & - & 10.94 & 101.0 & - & - \\
CDM~\cite{cdm} & - & - & 4.88 & 158.7 & - & - \\
RIN~\cite{rin} & - & - & 3.42 & 182.0 & - & - \\
LDM-4-G~\cite{rombach2022high} & - & - & 3.60 & 247.7 & - & - \\
SimpleDiff (U-Net)~\cite{hoogeboom2023simple} & - & - & 3.76 & 171.6 & - & - \\
\midrule
SimpleDiff (U-ViT)~\cite{hoogeboom2023simple} & - & - & 2.77 & 211.8 & - & - \\
Mask-GIT~\cite{git} & - & - & 6.18 & 182.1 & - & - \\
SiT-XL~\cite{ma2024sit} & 1400 & - & 2.06 & 277.5 & - & - \\
\rowcolor{teacherbg}DiT-XL/2~\cite{dit} & 1400 & - & 2.27 & 278.2 & - & - \\
\midrule
LiT-XL/2~\cite{lit} & 280 & 20\% & 2.32 & 265.2 & 100\% & \cmark \\
Hyena-X~\cite{grafting} & $\sim$28 & 2\% & 2.74 & 273.30 & 50\% & \xmark \\
Hyena-Y~\cite{grafting} & $\sim$28 & 2\% & 2.72 & 273.37 & 50\% & \xmark \\
\midrule
DiT$^5$-XL/2~\cite{t5paper} & 8 & 0.57\% & 2.48 & 267.9 & 100\% & \xmark \\
\rowcolor{oursbg}\ETf{}-XL/2 & 0 & 0\% & 9.56 & 157.1 & 100\% & \xmark \\
\rowcolor{oursbg}\ETf{}-XL/2 & 1 & 0.07\% & 3.94 & 220.1 & 100\% & \xmark \\
\rowcolor{oursbg}\ETf{}-XL/2 & 5 & 0.36\% & 2.50 & 257.1 & 100\% & \xmark \\
\bottomrule
\end{tabular}}
\end{table}

\subsection{Calibration Scale}
\label{app:scale}\label{app:gen_scale}
The default fit uses cached calibration: teacher activations are precomputed once for a fixed set of samples.
The scaled fit of \cref{tab:dit_zero,tab:dit_zero_full} uses online calibration: every step draws 32 entries from a pool of 16{,}384 ImageNet training latents, disjoint from the held-out images, samples a fresh latent from the variational autoencoder posterior, a fresh timestep from $[0,1000)$ and the class or the null label with equal probability, runs one teacher forward pass, and updates all 28 blocks against their own teacher attention outputs.
Both protocols use the same layer-wise objective, and all other settings follow \cref{tab:gen_hyper}.

\begin{center}
\small
\begin{tabular}{lll}
\toprule
Protocol & Teacher execution & Calibration samples \\
\midrule
Cached calibration & precomputed teacher activations & fixed \\
Online calibration & teacher forward at each fitting step & resampled \\
\bottomrule
\end{tabular}
\end{center}

Increasing the calibration pool from 512 to 16{,}384 images reduces FID-10K from 12.22 to 8.83 at 3{,}000 fitting steps.
Extending the fit to 12{,}000 steps further reduces FID to 5.71, with a smaller improvement to 5.57 at 30{,}000 steps (\cref{tab:dit_zero_full}).
The 3K and 12K rows of the online fit are intermediate states of a single 30{,}000-step run with a cosine schedule over 30{,}000 steps, and their GPU-hours are pro-rated.

\paragraph{Implementation details.}
At $256{\times}256$, the 30{,}000-step fit takes 18{,}113\,s on one H200 GPU, about 0.59\,s per step in steady state, with 14.6\,GB peak memory.
At $512{\times}512$, the 12{,}000-step fit takes 23{,}867\,s on one H100 GPU at 1.97\,s per step with 58.2\,GB peak memory. Both fits use FP32.

\begin{table}[H]
\small
\centering
\caption{Effect of calibration set size and fitting steps on DiT-XL/2 at $256{\times}256$ without fine-tuning. FID and IS are evaluated on 10K paired samples. Fit gives the GPU-hours and GPU type of the \ETf{} fit, and Img. / Steps the calibration images and Adam steps per block.}
\label{tab:dit_zero_full}
\setlength{\tabcolsep}{4pt}
\begin{tabular}{lcccc}
\toprule
Model & Fit & Img. / Steps & FID$\downarrow$ & IS$\uparrow$ \\
\midrule
\rowcolor{teacherbg}DiT-XL/2~\cite{dit} & -- & -- & 4.75 & 284.3 \\
\rowcolor{oursbg}\ETf{}-XL/2 & 0.6\,h, A100 & 512 / 3K & 12.22 & 158.2 \\
\rowcolor{oursbg}\ETf{}-XL/2 & 0.5\,h, H200 & 16K / 3K & 8.83 & 198.6 \\
\rowcolor{oursbg}\ETf{}-XL/2 & 2.0\,h, H200 & 16K / 12K & 5.71 & 261.1 \\
\rowcolor{oursbg}\ETf{}-XL/2 & 5.0\,h, H200 & 16K / 30K & \textbf{5.57} & \textbf{265.9} \\
\bottomrule
\end{tabular}
\end{table}

\subsection{Fine-Tuning and LoRA Adaptation}
\label{app:dit_ft}
Both initializations are fine-tuned for one epoch of 10{,}001 steps on the same batches.
\Cref{tab:dit_ft} compares raw and EMA weights after fine-tuning.
After one epoch of LoRA, random initialization reaches a raw FID-10K of 6.47, but its EMA weights yield 174.07.
With \ETf{}, the raw and EMA weights reach similar FID scores of 5.02 and 5.25.
The EMA is initialized from the weights before fine-tuning and updated with decay 0.9999, so after 10{,}001 steps it still carries a weight of $0.9999^{10001}\approx0.37$ on the initialization; the effect of initialization is therefore particularly pronounced when EMA is used under a short fine-tuning budget.

\begin{table}[H]
\small
\centering
\caption{Raw and EMA weights after DiT fine-tuning at $256{\times}256$. Full fine-tuning is evaluated on 50K samples, and one-epoch LoRA, applied after the 12{,}000-step scaled fit, on 10K samples.}
\label{tab:dit_ft}
\setlength{\tabcolsep}{4pt}
\begin{tabular}{llcccc}
\toprule
\rowcolor{groupbg}\multicolumn{6}{l}{\emph{Full fine-tuning, raw weights (FID-50K)}} \\
Initialization & Epochs & FID$\downarrow$ & IS$\uparrow$ & & \\
\midrule
Random & 1 & 4.54 & 191.8 & & \\
\rowcolor{oursbg}\ETf{} & 1 & \textbf{3.73} & \textbf{208.5} & & \\
Random & 5 & 4.60 & 188.8 & & \\
\rowcolor{oursbg}\ETf{} & 5 & \textbf{4.03} & \textbf{194.4} & & \\
\midrule
\rowcolor{groupbg}\multicolumn{6}{l}{\emph{One epoch of LoRA (FID-10K)}} \\
Initialization & & Raw FID$\downarrow$ & Raw IS$\uparrow$ & EMA FID$\downarrow$ & EMA IS$\uparrow$ \\
\midrule
Random & & 6.47 & 220.3 & 174.07 & 7.0 \\
\rowcolor{oursbg}\ETf{} & & \textbf{5.02} & \textbf{268.0} & \textbf{5.25} & \textbf{264.7} \\
\bottomrule
\end{tabular}
\end{table}

\subsection{Resolution Scaling and Hybrid Attention}
\label{app:gen_res}
At $512{\times}512$, replacing all 28 attention blocks gives an FID-10K of 18.00 after the default 3{,}000-step calibration and 9.99 after the 12{,}000-step online calibration, compared with 5.37 for the teacher (\cref{tab:dit_res}).
We construct hybrid models by restoring softmax attention in eight blocks of the model calibrated for 12{,}000 steps.
The retained blocks are selected either by their held-out alignment errors or at regular intervals.
The error-based selection retains blocks 7--14 and achieves an FID of 6.92, compared with 8.52 for the uniform selection that retains every third block from 3 to 24.
No additional fitting is performed after restoring the softmax blocks, since each block was fitted from teacher inputs.

In FP32 on one H100 GPU with batch size 32, one guided forward pass takes 0.899\,s for the teacher, 0.876\,s for the fully converted model and 0.883 to 0.884\,s for the hybrids.
At this sequence length, the reduction in end-to-end latency remains small.

\begin{table}[H]
\small
\centering
\caption{Hybrid attention configurations for DiT-XL/2 at $512{\times}512$ without fine-tuning, evaluated by FID-10K and IS on paired samples. Softmax counts the blocks that keep the teacher's softmax attention, and the other columns follow \cref{tab:dit_zero_full}.}
\label{tab:dit_res}
\setlength{\tabcolsep}{3pt}
{%
\begin{tabular}{lccccc}
\toprule
Model & Softmax & Fit & Img. / Steps & FID$\downarrow$ & IS$\uparrow$ \\
\midrule
\rowcolor{teacherbg}DiT-XL/2~\cite{dit} & 28 / 28 & -- & -- & 5.37 & 246.3 \\
\rowcolor{oursbg}\ETf{}-XL/2 & 0 / 28 & 2.3\,h, A100 & 512 / 3K & 18.00 & 121.6 \\
\rowcolor{oursbg}\ETf{}-XL/2 & 0 / 28 & 6.6\,h, H100 & 16K / 12K & 9.99 & 184.4 \\
\rowcolor{oursbg}\ETf{}-XL/2 uniform hybrid & 8 / 28 & 6.6\,h, H100 & 16K / 12K & 8.52 & 199.8 \\
\rowcolor{oursbg}\ETf{}-XL/2 error-based hybrid & 8 / 28 & 6.6\,h, H100 & 16K / 12K & \textbf{6.92} & \textbf{244.9} \\
\bottomrule
\end{tabular}}
\end{table}

\subsection{Noise Prediction and Guidance Error}
\label{app:dit_diag}
We evaluate the converted models on 256 held-out samples, measuring the relative errors of the predicted noise over all timesteps and over the least noisy quarter, of the attention outputs averaged over blocks, and of the conditional--unconditional prediction difference $\epsilon_c-\epsilon_u$ used in classifier-free guidance (\cref{tab:dit_fit_diag}).
The longer fit lowers every error.
The guidance error stays high even when the noise prediction error is within a few percent.
The two $512^2$ hybrids have similar noise prediction errors but differ in their guidance errors (0.620 versus 0.773) and Inception Scores (244.9 versus 199.8).

\begin{table}[H]
\small
\centering
\caption{Relative errors of noise prediction, attention outputs, and classifier-free guidance on 256 held-out samples. $t{<}250$ restricts the noise error to the least noisy quarter of diffusion timesteps ($t=0$ is clean, $t=999$ is the noisiest), and CFG is $\epsilon_c-\epsilon_u$.}
\label{tab:dit_fit_diag}
\setlength{\tabcolsep}{4pt}
\begin{tabular}{llcccc}
\toprule
Res. & Initialization & $\epsilon$ & $t{<}250$ & Block & CFG \\
\midrule
\multirow{3}{*}{$256^2$} & Random & 0.227 & 0.479 & 0.454 & 1.180 \\
 & \ETf{} 512 / 3K & 0.084 & 0.180 & 0.048 & 0.825 \\
 & \ETf{} 16K / 30K & 0.061 & 0.132 & 0.024 & 0.701 \\
\midrule
\multirow{5}{*}{$512^2$} & Random & 0.242 & 0.463 & 0.530 & 1.330 \\
 & \ETf{} 512 / 3K & 0.091 & 0.190 & 0.056 & 1.052 \\
 & \ETf{} 16K / 12K & 0.076 & 0.158 & 0.038 & 0.963 \\
 & \quad + largest-error 8 & 0.054 & 0.115 & 0.017 & 0.620 \\
 & \quad + every third & 0.052 & 0.110 & 0.025 & 0.773 \\
\bottomrule
\end{tabular}
\end{table}

\section{Additional Text-to-Image Generation Results}
\label{app:sd35}
\subsection{SD3.5 Architecture and Evaluation}
\label{app:t2i}
SD3.5-\Tf{} replaces the 13 image-token self-attention blocks 0 to 12 and the joint attention of blocks 19 to 23 with TTT layers.
Each TTT layer uses a two-layer multilayer perceptron inner model with an L2 inner loss, instance-normalized keys, $3\times3$ depth-wise convolutions on the image tokens of $Q$ and $K$, and the inherited RMSNorm.
In the joint blocks, text and image tokens share one TTT layer.
\ETf{} fits each module to the teacher's softmax output on 112 or 896 Flux-generated image--caption pairs~\cite{lehduong2024fluxgenerated}, each noised at two timesteps.
\Cref{tab:sd35_full} reports all DPG-Bench and GenEval categories.
Relative to the softmax teacher, \ETf{} changes DPG-Bench by $+0.07$ (95\% bootstrap CI: $-0.40$ to $+0.53$) and GenEval by $-0.02$ ($-0.036$ to $-0.004$).
The paired bootstrap resamples prompts, averaging the four images of each prompt first, stratifies GenEval by task, and uses 2{,}000 replicates with percentile intervals.
\Cref{fig:sd35_pairs} compares samples from the teacher and the zero-step model.
\ifdefined\etfTile\else\newlength{\etfTile}\fi
\ifdefined\etfGap\else\newlength{\etfGap}\fi
\begin{figure}[t]
\centering
\setlength{\etfTile}{0.232\columnwidth}%
\setlength{\etfGap}{0.004\columnwidth}%
\begin{minipage}{\dimexpr4\etfTile+4\etfGap+1.2em\relax}%
\lineskip=0pt\lineskiplimit=0pt%
\rotatebox{90}{\makebox[\etfTile][c]{\scriptsize SD3.5-Medium}}\hspace{\etfGap}%
\includegraphics[width=\etfTile]{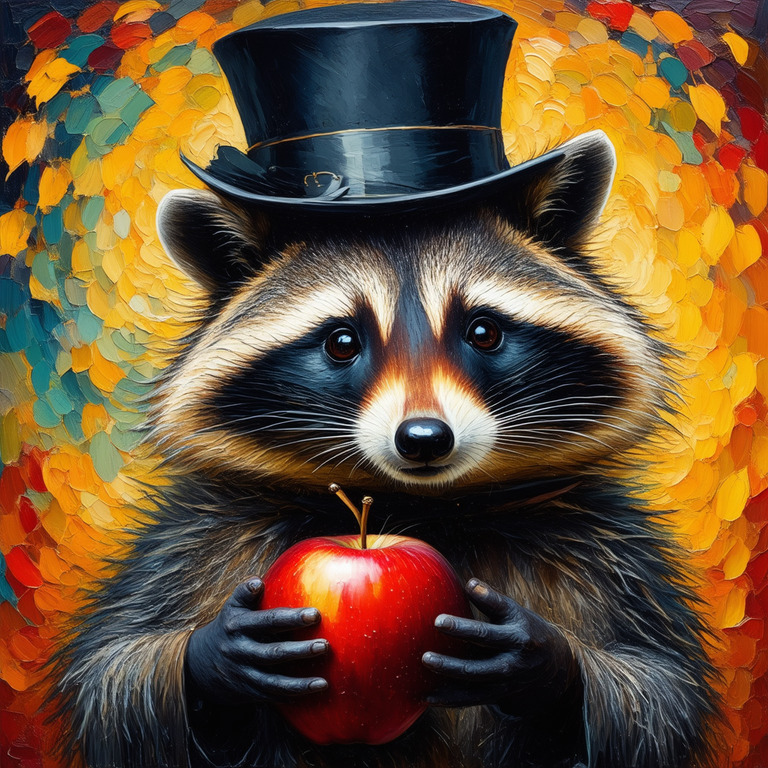}\hspace{\etfGap}%
\includegraphics[width=\etfTile]{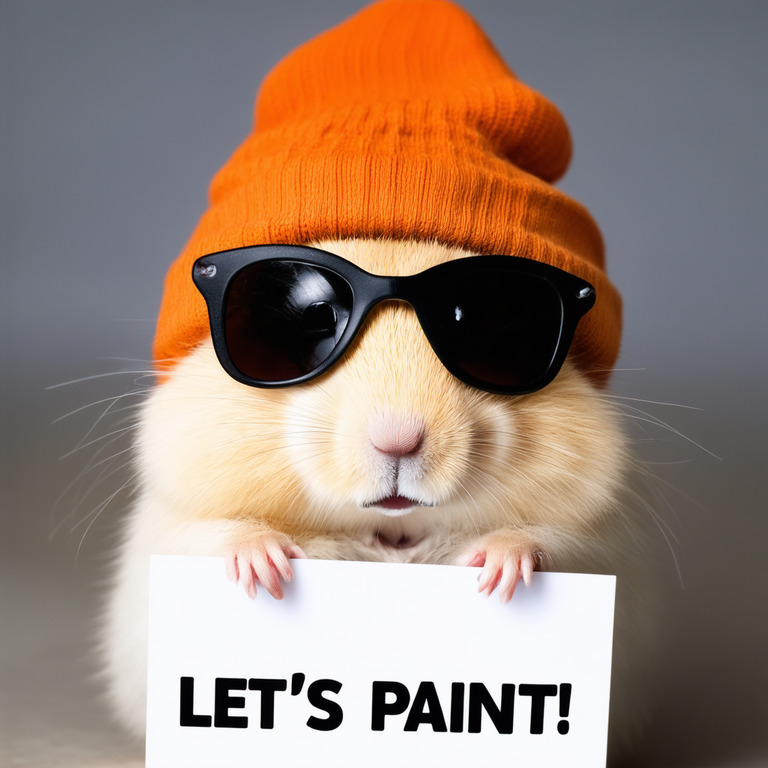}\hspace{\etfGap}%
\includegraphics[width=\etfTile]{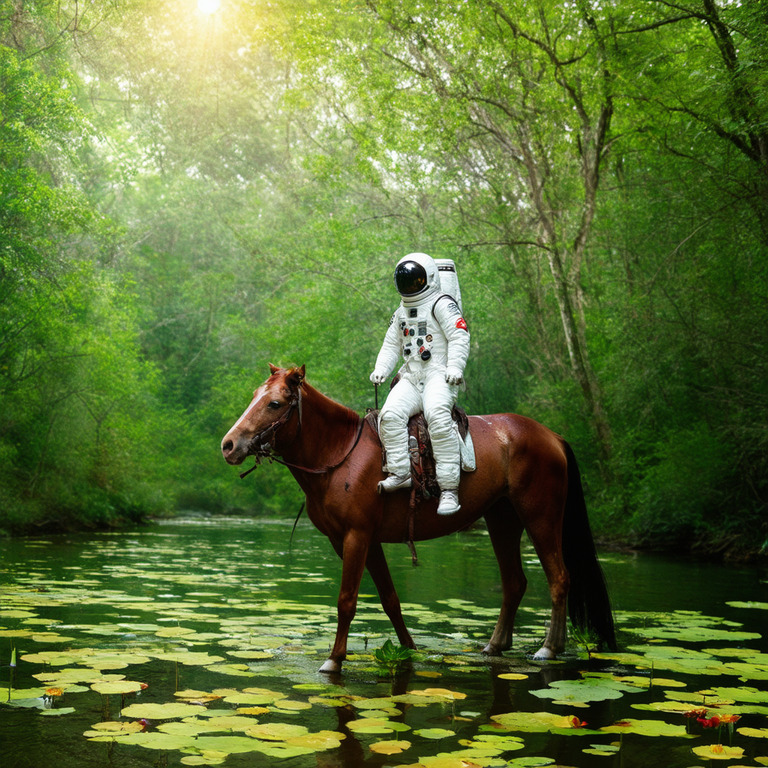}\hspace{\etfGap}%
\includegraphics[width=\etfTile]{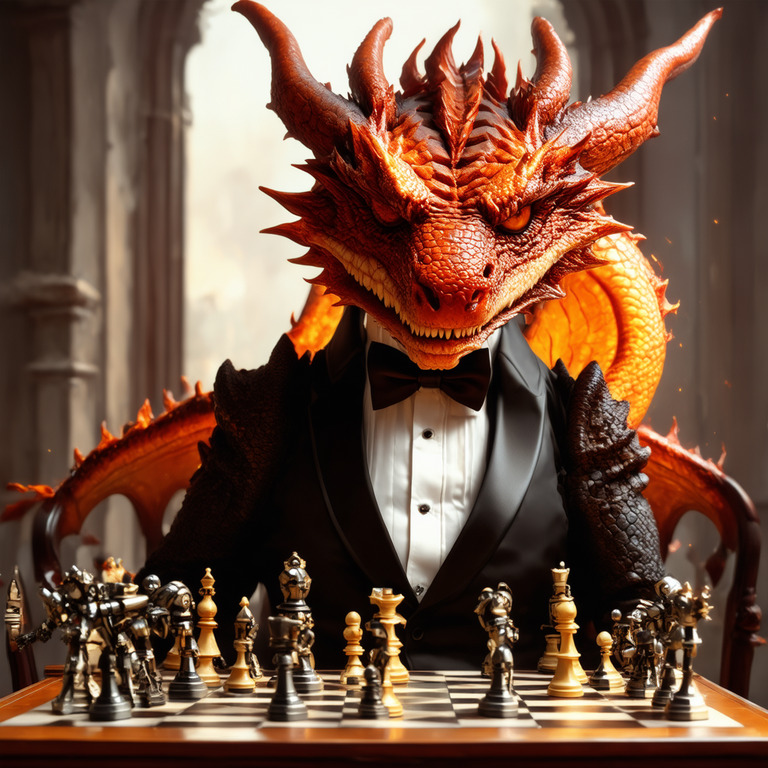}\\[\etfGap]%
\rotatebox{90}{\makebox[\etfTile][c]{\scriptsize SD3.5-\ETf{}}}\hspace{\etfGap}%
\includegraphics[width=\etfTile]{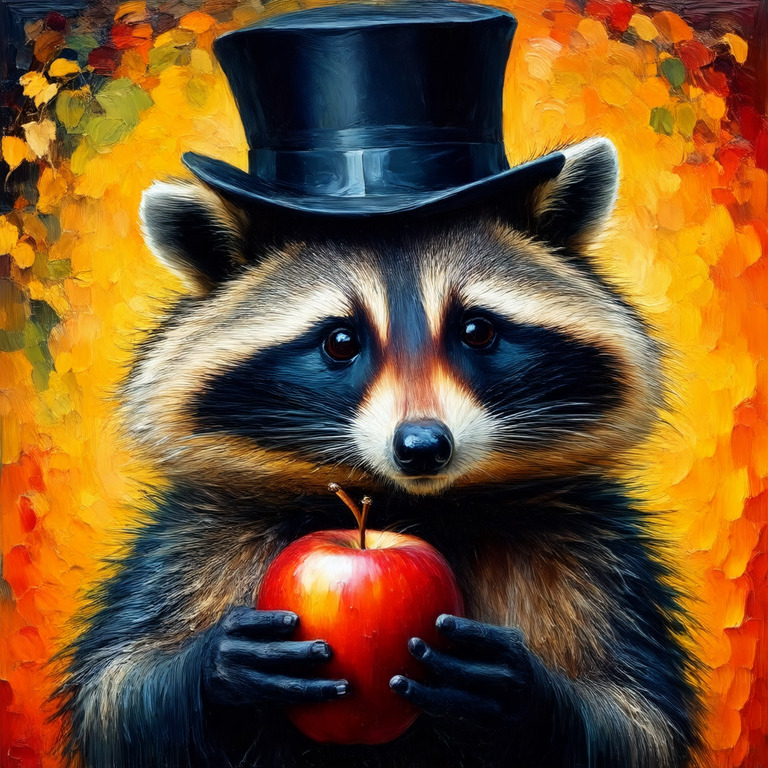}\hspace{\etfGap}%
\includegraphics[width=\etfTile]{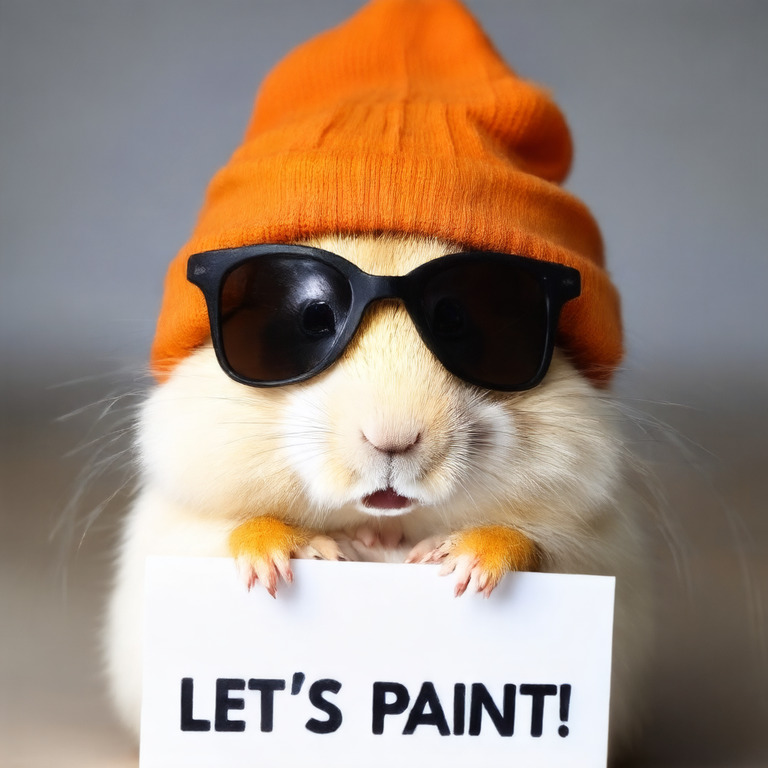}\hspace{\etfGap}%
\includegraphics[width=\etfTile]{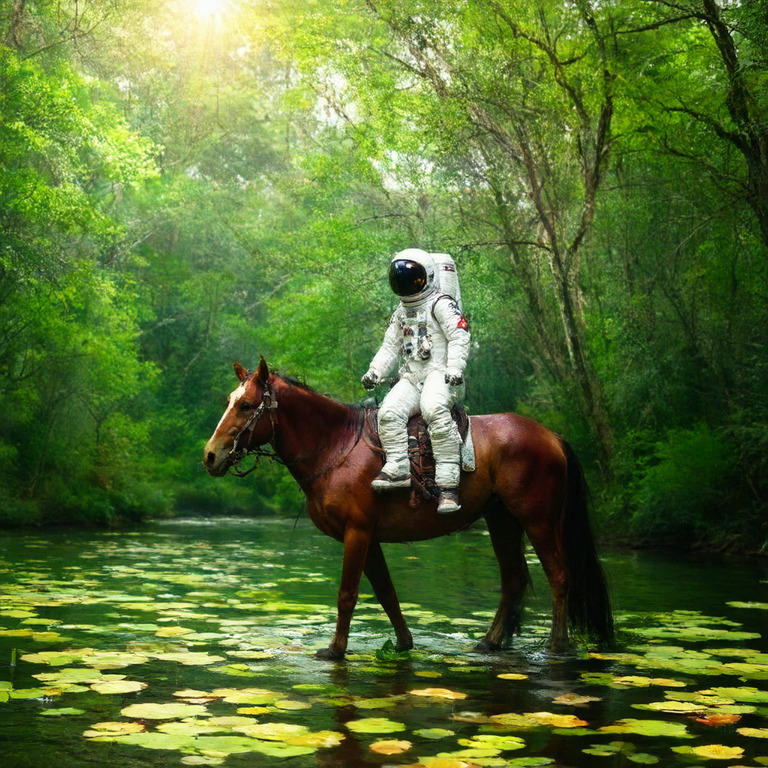}\hspace{\etfGap}%
\includegraphics[width=\etfTile]{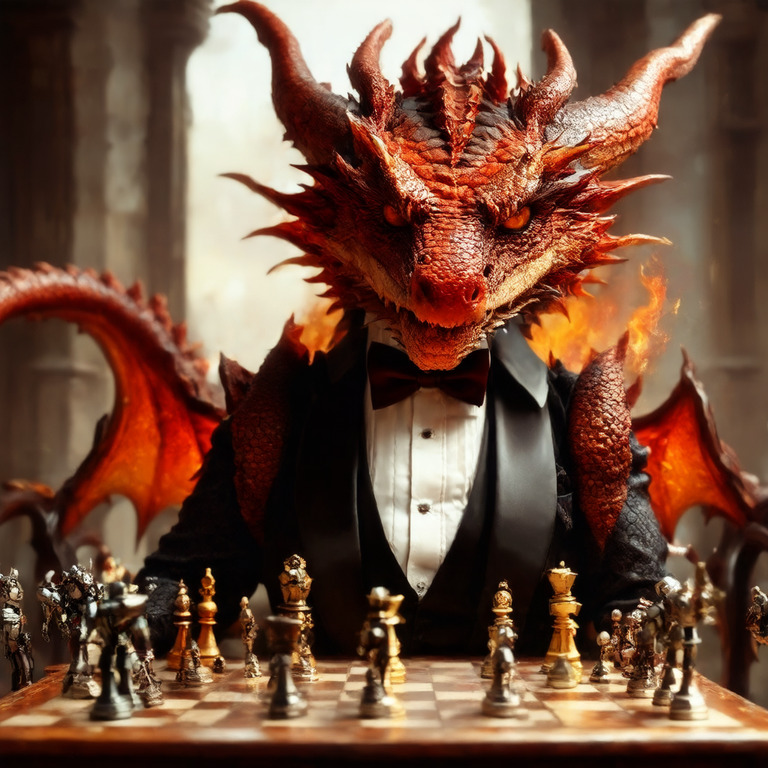}%
\end{minipage}
\vskip -0.05in
\caption{Image generation before and after TTT conversion. Top: SD3.5-Medium. Bottom: SD3.5-\ETf{} without fine-tuning. Each column shares the text prompt and initial noise.}
\label{fig:sd35_pairs}
\vskip -0.15in
\end{figure}

\begin{table}[H]
\small
\centering
\caption{Per-category DPG-Bench and GenEval scores on SD3.5-Medium, extending \cref{tab:sd35_main_results}. Steps counts fine-tuning steps after conversion, with 3{,}000 steps of full fine-tuning or 800 steps of rank-8 LoRA; latency is in \cref{tab:sd35_cost}.}
\label{tab:sd35_full}
\vspace{1mm}
\setlength{\tabcolsep}{3.2pt}
\resizebox{\textwidth}{!}{%
\begin{tabular}{lcccccccccccccc}
\toprule
\multirow{2}{*}{Method} & \multirow{2}{*}{Steps} & \multicolumn{6}{c}{DPG-Bench$\uparrow$} & \multicolumn{7}{c}{GenEval$\uparrow$} \\
\cmidrule(lr){3-8} \cmidrule(lr){9-15}
 & & Global & Entity & Attribute & Relation & Other & Overall & Single & Two & Count & Color & Position & Attr. & Overall \\
\midrule
\rowcolor{teacherbg}SD3.5-Medium & -- & 84.42 & 89.92 & 88.35 & 93.29 & 80.20 & 84.16 & 1.00 & 0.84 & 0.60 & 0.83 & 0.20 & 0.53 & 0.67 \\
SD3.5-\Tf{} & 3{,}000 & 83.74 & 89.94 & \underline{88.20} & 92.97 & \underline{84.70} & 83.81 & \textbf{1.00} & \underline{0.87} & \textbf{0.69} & \underline{0.81} & \textbf{0.24} & \underline{0.58} & \underline{0.70} \\
\midrule
\rowcolor{oursbg}SD3.5-\ETf{} (112 img.) & 0 & 82.75 & 89.98 & 86.78 & 93.58 & 82.10 & 83.93 & 0.98 & 0.79 & 0.55 & 0.76 & \underline{0.22} & 0.44 & 0.62 \\
\rowcolor{oursbg}SD3.5-\ETf{} (896 img.) & 0 & \underline{84.04} & \underline{90.21} & 87.28 & \underline{93.72} & 81.80 & \underline{84.23} & \underline{0.99} & 0.82 & 0.56 & 0.80 & 0.20 & 0.51 & 0.65 \\
\rowcolor{oursbg}SD3.5-\ETf{} (896 img., 12K fit) & 0 & \textbf{84.35} & 89.69 & 87.81 & 93.22 & 81.20 & 83.90 & \underline{0.99} & 0.84 & 0.62 & 0.80 & 0.21 & 0.53 & 0.66 \\
\midrule
\rowcolor{teacherbg}SD3.5-Medium + LoRA & 800 & 84.35 & 90.77 & 88.67 & 93.41 & 83.60 & 85.08 & 0.99 & 0.89 & 0.72 & 0.85 & 0.23 & 0.62 & 0.72 \\
SD3.5-\Tf{} + LoRA & 800 & 76.75 & 86.89 & 82.44 & 92.07 & 83.00 & 78.63 & 0.95 & 0.62 & 0.49 & 0.60 & 0.19 & 0.28 & 0.52 \\
\rowcolor{oursbg}SD3.5-\ETf{} + LoRA (896 img.) & 800 & 83.97 & \textbf{91.10} & \textbf{88.74} & \textbf{93.92} & \textbf{85.20} & \textbf{85.46} & \textbf{1.00} & \textbf{0.91} & \underline{0.68} & \textbf{0.83} & \textbf{0.24} & \textbf{0.62} & \textbf{0.71} \\
\bottomrule
\end{tabular}
}
\vskip -0.1in
\end{table}

\subsection{Calibration Cost and Memory}
\label{app:sd35_cost}
The full 896-image calibration, including image and caption encoding and teacher capture, peaks at 24.2\,GB of GPU memory and 332\,GiB of host memory, with the cached teacher activations kept in host memory.
In a per-module benchmark with 112 calibration images, streaming the cached activations from host memory lowers the peak fitting memory from 29.6 to 5.7\,GB for a self-attention module and from 32.1 to 6.3\,GB for a joint-attention module.
In a 200-step test on these two modules, prefetching mini-batches on a separate CUDA stream preserves the fitting speed and produces bit-identical parameters.

\subsection{Calibration Scale}
\label{app:sd35_calib}
Increasing the calibration set from 112 to 896 images improves DPG-Bench from 83.93 to 84.23 and GenEval from 0.62 to 0.65 (\cref{tab:sd35_calib}).
A longer fit of 12{,}000 steps per module with batch 16 further improves GenEval to 0.66, with a 95\% bootstrap CI of the difference to the teacher from $-0.017$ to $+0.014$, while DPG-Bench changes to 83.90.
In \cref{fig:sd35_loss}, the LoRA loss from \ETf{} initialization begins at 0.203 and ends at 0.194, close to the 0.187 of the teacher with LoRA, while that from random initialization falls from 1.60 to 0.24.

\begin{table}[H]
\small
\centering
\caption{Effect of calibration set size and fitting steps on SD3.5-\ETf{} without fine-tuning. GPU-hours are measured on H100 and include encoding and teacher capture.}
\label{tab:sd35_calib}
\begin{tabular}{ccccc}
\toprule
Images & Steps per module & GPU-hours & DPG$\uparrow$ & GenEval$\uparrow$ \\
\midrule
112 & 3{,}000 & 1.03 & 83.93 & 0.62 \\
896 & 3{,}000 & 2.30 & \textbf{84.23} & 0.65 \\
896 & 12{,}000 & 10.4 & 83.90 & \textbf{0.66} \\
\bottomrule
\end{tabular}
\end{table}

\section{Additional Ablations}
\label{app:ablation}
\subsection{Analytical Initializations}
\label{app:abl_init}
We evaluate two zero-gate constructions on the CLS DeiT-T teacher (\cref{tab:init}). Both set $W_3=0$, with different analytical choices of $W_1$ and $W_2$:
\begin{itemize}
\item Both initialize $W_1$ with a balanced discrete-cosine frame of rank 63, keeping $\mathrm{SiLU}$ in its near-linear regime so that $\phi(q)^\top\phi(k)\approx c+q\,MM^\top\mathrm{IN}(k)^\top$, and start $W_2$ from an anchor-column matrix.
\item Zero-gate initialization A solves the kernel metric $R=MM^\top$ as a positive semidefinite matrix by ridge regression with the alternating direction method of multipliers, targeting half of the local teacher output plus half of the teacher residual.
\item Zero-gate initialization B solves per-head scales by least squares and then $R$ by a joint positive semidefinite ridge regression in the output space (ridge $0.003\,\mathrm{tr}/p$), and rescales $W_2$ accordingly.
\end{itemize}
With $W_3=0$, only $W_3$ changes during the first inner update (\cref{prop:dead}). After one epoch of LoRA, during which $W_2$, $W_3$ and the convolutions of the zero-gate initializations are frozen, both remain within 0.5 points of random initialization.
The \ETf{} row of \cref{tab:init} fits only the new parameters for 1{,}000 steps on 1{,}024 images.
The least-squares initialization in \cref{tab:fo} instead fits $W_3$ on the GAP teacher by streamed normal equations with five damped iterations, keeping $W_1$, $W_2$ and the convolutions at the random initialization of \Tf{}.
\begin{table}[H]
\small
\centering
\caption{Zero-gate initializations and \ETf{} on \Tfp{}-T with a class-token DeiT-T teacher, before and after one epoch of fine-tuning (ImageNet-1K top-1). Grad. marks methods that use gradients.}
\label{tab:init}
\begin{tabular}{lcccc}
\toprule
Initialization & Grad. & 0 ep & 1 ep LoRA & 1 ep full \\
\midrule
Random (\Tf{}) & -- & 42.70 & 68.87 & 68.86 \\
\midrule
Zero-gate A, $W_3{=}0$ & \xmark & 67.14 & 69.35 & -- \\
Zero-gate B, $W_3{=}0$ & \xmark & 61.05 & 69.29 & -- \\
\midrule
\rowcolor{oursbg}\ETf{} & \cmark & 67.97 & 70.14 & 70.24 \\
\bottomrule
\end{tabular}
\vskip -0.1in
\end{table}

\subsection{First-Order and Exact Differentiation}
\label{app:abl_fo}
\begin{figure}[t]
\centering
\includegraphics{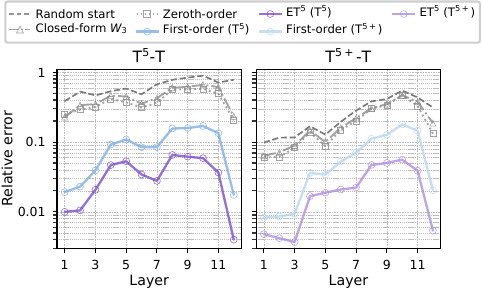}
\vskip -0.1in
\caption{Layer-wise alignment error on 128 held-out ImageNet training images. Left: \Tf{}-T. Right: \Tfp{}-T.}
\label{fig:layer_err}
\vskip -0.1in
\end{figure}

Restricted to $W_1,W_2,W_3$, the cosine similarity between the first-order and the exact gradient is 0.9994 to 0.9999 at random initialization and 0.63 to 0.98 across the layers of \Tf{}-T and \Tfp{}-T after calibration.
Over all fitted parameters of \Tf{}-T, including the projections, it drops to 0.60 in the last layer, the value quoted in \cref{sec:ablation}.
As shown in \cref{fig:layer_err}, the first-order fit leaves per-layer errors 1.7 to 4.4 times larger, mostly in the last layers.
Increasing the first-order fitting time to 4.2 times that of the exact fit raises \Tf{}-T accuracy to 66.88\%, compared with 70.41\% for exact differentiation (\cref{tab:fo_time}).
Gradient-free fits, which solve $W_3$ in closed form with fixed-point iterations or use zeroth-order search~\cite{malladi2023mezo}, leave per-layer errors of 0.2 to 0.7, against 0.004 to 0.07 for the exact fit.

\begin{table}[H]
\small
\centering
\caption{First-order and exact differentiation at different calibration budgets (zero-epoch ImageNet top-1). Time is normalized to the exact fit of each architecture with activations streamed from host memory, which takes 1{,}768\,s for \Tf{}-T and 2{,}849\,s for \Tfp{}-T on H200 GPUs.}
\label{tab:fo_time}
\begin{tabular}{llcc}
\toprule
Model & Gradient & Time & Top-1 \\
\midrule
\multirow{3}{*}{\Tf{}-T} & First-order & 2.1$\times$ & 66.70 \\
 & First-order & 4.2$\times$ & 66.88 \\
 & \cellcolor{oursbg}Exact & \cellcolor{oursbg}1.0$\times$ & \cellcolor{oursbg}\textbf{70.41} \\
\midrule
\multirow{3}{*}{\Tfp{}-T} & First-order & 1.3$\times$ & 68.91 \\
 & First-order & 2.5$\times$ & 68.86 \\
 & \cellcolor{oursbgB}Exact & \cellcolor{oursbgB}1.0$\times$ & \cellcolor{oursbgB}\textbf{71.32} \\
\bottomrule
\end{tabular}
\end{table}

\paragraph{Switching the gradient during calibration.}
We switch the gradient type at step 15{,}000 of the 30{,}000-step fit and keep the learning-rate schedule and optimizer state.
Switching from first-order to exact differentiation raises \Tf{}-T from 65.47\% to 69.46\% and \Tfp{}-T to 70.99\%, close to the 71.32\% of the exact fit.
Switching from exact to first-order differentiation lowers \Tf{}-T from 70.41\% to 69.95\% and \Tfp{}-T from 71.32\% to 70.12\%.
Exact differentiation is therefore useful in both halves of the fit.

\paragraph{Inner models.}
\Cref{tab:fo_inner} replaces the SwiGLU inner model of \Tf{}-T and keeps the rest of the architecture.
Exact differentiation improves every inner model.
The gain is 2.1 to 2.4 points for a linear inner model, where the first-order and exact gradients of $W_1$ coincide and only the projections receive the extra signal, and 6.8 to 13.7 points for nonlinear inner models.
With the MSE inner loss, the first-order fit of the SwiGLU inner model diverges, while the exact fit reaches 68.48\% with one inner step and 68.63\% with two.
With 8{,}192 images and 30{,}000 steps, the linear inner model reaches 64.40\% with exact and 62.51\% with first-order differentiation, and the two-step SwiGLU model with the MSE loss reaches 70.24\% with exact differentiation.

\begin{table}[H]
\small
\centering
\caption{First-order and exact differentiation for different inner models of \Tf{}-T, calibrated on 1{,}024 images with 3{,}000 steps per layer (zero-epoch ImageNet top-1).}
\label{tab:fo_inner}
\begin{tabular}{llccc}
\toprule
Inner model & Inner loss & First-order & Exact & Gain \\
\midrule
Linear & Dot product & 60.06 & 62.19 & +2.13 \\
Linear & MSE & 59.67 & 62.06 & +2.39 \\
One gated layer & Dot product & 53.10 & 66.81 & +13.71 \\
Two-layer MLP & Dot product & 59.82 & 66.57 & +6.75 \\
Three-layer MLP & Dot product & 57.51 & 66.29 & +8.78 \\
\rowcolor{oursbg}SwiGLU (\Tf{}) & Dot product & 56.34 & 68.34 & +12.00 \\
SwiGLU & MSE & diverged & 68.48 & -- \\
SwiGLU, two inner steps & MSE & diverged & 68.63 & -- \\
\bottomrule
\end{tabular}
\end{table}

\paragraph{Class-conditional generation.}
On DiT-XL/2 at $256{\times}256$, calibrated on 512 images with 3{,}000 steps per block, first-order differentiation gives an FID-10K of 39.58 and an IS of 65.6, compared with 12.22 and 158.2 for exact differentiation on the same samples.
Its held-out relative error of the noise prediction is 0.126, against 0.084 for the exact fit.
Without gradient clipping, the first-order fit diverges in 12 of the 28 blocks, so this run clips the gradient norm at 1.0.

\paragraph{Response to input perturbations.}
We perturb 25\% of the context tokens of 128 held-out images with Gaussian noise or replace them with the image mean, or replace a $4\times4$ block of tokens with the same block of another image, and compare the change of the student attention output on the unperturbed tokens, $\Delta T$, with that of the teacher, $\Delta A$.
\Cref{tab:response} reports the response error $\|\Delta T-\Delta A\|^2/\|\Delta A\|^2$ averaged over layers.
\ETf{} gives the lowest error under all three perturbations, so the calibrated layers reproduce how the teacher responds to changes of the context, not only its output on the calibration images.

\begin{table}[H]
\small
\centering
\caption{Response error of the attention output to context perturbations, averaged over the 12 layers (lower is better).}
\label{tab:response}
\begin{tabular}{lcccccc}
\toprule
 & \multicolumn{3}{c}{\Tf{}-T} & \multicolumn{3}{c}{\Tfp{}-T} \\
\cmidrule(lr){2-4}\cmidrule(lr){5-7}
Initialization & Noise & Mask & Block & Noise & Mask & Block \\
\midrule
Random & 1.00 & 1.00 & 1.00 & 0.76 & 0.77 & 0.83 \\
Closed form & 1.13 & 1.66 & 1.53 & 0.79 & 0.93 & 0.92 \\
First-order fit & 0.83 & 0.85 & 0.58 & 0.60 & 0.55 & 0.47 \\
\rowcolor{oursbg}\ETf{} & \textbf{0.51} & \textbf{0.40} & \textbf{0.27} & \textbf{0.34} & \textbf{0.23} & \textbf{0.19} \\
\bottomrule
\end{tabular}
\end{table}

\subsection{Teacher and Student Inputs}
\label{app:abl_input}
\ETf{} calibrates every layer on the teacher's attention inputs, so all layers can be fitted in parallel.
We compare it with calibration on the inputs produced by the already calibrated student layers, using as target either the teacher attention applied to the student input or the original teacher output.
On \Tf{}-T with 8{,}192 images and 30{,}000 steps, the two student-input variants reach 70.36\% and 70.00\%, and refining the \ETf{} fit for 10{,}000 further steps on student inputs reaches 70.38\%, against 70.41\% for \ETf{}.
With 1{,}024 images and 3{,}000 steps, teacher inputs and the first student-input variant differ by at most 0.03 points on both \Tf{}-T and \Tfp{}-T.
Teacher inputs therefore lose no accuracy while keeping layer-wise calibration parallel.

\subsection{Inner Update Magnitude}
\label{app:abl_inner}
We measure the relative parameter change induced by one inner update and evaluate the calibrated model with $\eta=0$; \cref{tab:inner} reports both quantities across layers.
With $\Delta W_j=W'_j-W_j$, the ratio $\|\Delta W_j\|_F/\|W_j\|_F$ is computed with $\Delta W_j$ stacked over the 64 images of one held-out batch and all heads, so it scales with the batch size and is comparable only across layers and architectures.
The update of $W_3$ is the largest relative change, and disabling the update reduces dev1000 top-1 of \Tf{}-T from 75.3\% to 0.9\%.

\begin{table}[H]
\small
\centering
\caption{Layer-wise alignment error and relative parameter updates in calibrated TTT models. Error is the held-out relative error of the attention output on 128 images, and $\Delta W_j=W'_j-W_j$ is stacked over a 64-image batch.}
\label{tab:inner}
\setlength{\tabcolsep}{4pt}
\begin{tabular}{ccccccccc}
\toprule
 & \multicolumn{4}{c}{\Tf{}-T} & \multicolumn{4}{c}{\Tfp{}-T} \\
\cmidrule(lr){2-5}\cmidrule(lr){6-9}
Layer & Error & Error, $\eta{=}0$ & $\|\Delta W_1\|/\|W_1\|$ & $\|\Delta W_3\|/\|W_3\|$ & Error & Error, $\eta{=}0$ & $\|\Delta W_1\|/\|W_1\|$ & $\|\Delta W_3\|/\|W_3\|$ \\
\midrule
1 & 0.010 & 0.099 & 0.64 & 0.9 & 0.005 & 0.140 & 0.68 & 1.5 \\
2 & 0.010 & 0.232 & 0.83 & 3.9 & 0.004 & 0.117 & 1.21 & 7.6 \\
3 & 0.021 & 0.145 & 0.31 & 2.0 & 0.004 & 0.091 & 0.51 & 5.5 \\
4 & 0.047 & 0.300 & 0.59 & 4.7 & 0.017 & 0.178 & 0.96 & 7.1 \\
5 & 0.053 & 0.395 & 0.93 & 5.3 & 0.019 & 0.160 & 1.08 & 8.7 \\
6 & 0.034 & 0.340 & 1.66 & 6.9 & 0.021 & 0.260 & 2.27 & 7.1 \\
7 & 0.028 & 0.493 & 2.48 & 10.7 & 0.022 & 0.553 & 3.06 & 6.7 \\
8 & 0.065 & 0.604 & 1.46 & 9.1 & 0.047 & 0.435 & 1.63 & 11.3 \\
9 & 0.062 & 0.703 & 1.70 & 14.9 & 0.050 & 0.539 & 2.28 & 10.8 \\
10 & 0.059 & 0.794 & 1.66 & 14.3 & 0.056 & 0.688 & 2.35 & 20.3 \\
11 & 0.037 & 0.682 & 1.89 & 9.9 & 0.039 & 0.618 & 2.38 & 6.9 \\
12 & 0.004 & 0.680 & 2.38 & 3.0 & 0.005 & 0.940 & 2.91 & 2.9 \\
\midrule
dev1000 top-1 & \multicolumn{2}{c}{75.3 / 0.9} & & & \multicolumn{2}{c}{75.2 / 7.1} & & \\
\bottomrule
\end{tabular}
\end{table}

\subsection{Effective Attention}
\label{sec:case}
We define the effective attention from token $i$ to query $q$ as the norm of the Jacobian of the layer output $o_q$ with respect to the value vector $v_i$,
\begin{equation}
  a^{\mathrm{eff}}_{qi}=\Big\|\frac{\partial o_q}{\partial v_i}\Big\|_F,
\end{equation}
taken jointly over all heads and channels and normalized to sum to one over $i$; for the teacher we use the head-averaged softmax attention row.
We evaluate layers 3, 6, 9 and 12, the first 32 dev1000 images and four fixed query patches, and compute the Pearson correlation between the student and teacher maps for each map before averaging, which gives the numbers in \cref{fig:obs} and the Attn.~corr. column of \cref{tab:fo}.
Normalization by the maximum is used only for visualization.

\subsection{Comparison with Knowledge Distillation}
\label{app:abl_kd}
Under the 5-epoch FP16 recipe with KD on \Tf{}-T, adding the attention-output distillation of \citet{qin2026copy} to fine-tuning from random initialization reaches 70.11\%, against 71.12\% for \ETf{}.

\Cref{tab:fair} compares layer-wise calibration with end-to-end distillation using the same 8{,}192 images.
We evaluate distillation at budgets of $B$, $4B$ and $16B$, where $B$ is the calibration time of \ETf{}.
At $16B$, distillation reaches 70.68\% on \Tf{}-T and 71.21\% on \Tfp{}-T.
The attention-output loss changes the results by at most 0.4 points, and adding cross-entropy (CE) to the distillation objective reduces validation accuracy in this setting.

\begin{table}[H]
\small
\centering
\caption{Comparison of layer-wise calibration and end-to-end distillation on 8{,}192 ImageNet images. Training budgets are expressed relative to the \ETf{} calibration time on one H200 GPU, $B=948$\,s for \Tf{}-T and 1{,}554\,s for \Tfp{}-T, including teacher capture with activations kept on the GPU.}
\label{tab:fair}
\begin{tabular}{lllcc}
\toprule
Initialization & Objective & Budget & \Tf{}-T & \Tfp{}-T \\
\midrule
Random & KD & $B$ & 67.62 & 69.68 \\
Random & KD & $4B$ & 69.60 & 70.64 \\
Random & KD & $16B$ & 70.60 & 71.21 \\
Random & KD + Attn. & $B$ & 68.03 & 69.66 \\
Random & KD + Attn. & $4B$ & 69.84 & 70.75 \\
Random & KD + Attn. & $16B$ & 70.68 & 71.21 \\
Random & CE + KD & $B$ / $4B$ / $16B$ & 64.69 / 64.31 / 63.66 & 67.02 / 65.78 / 64.47 \\
\midrule
\rowcolor{oursbg}\ETf{} fit & -- & $B$ & 70.41 & 71.32 \\
\rowcolor{oursbg}\ETf{} fit + KD & KD & $B$ + $3B$ & 70.53 & 71.13 \\
\rowcolor{oursbg}\ETf{} fit + KD & KD & $B$ + $15B$ & 70.80 & 71.20 \\
\bottomrule
\end{tabular}
\end{table}

\subsection{Fine-Tuning Dynamics}
\label{app:abl_opt}\label{app:ready}
Calibration increases the local curvature of the fine-tuning objective, particularly along the new TTT parameters (\cref{tab:hessian}).
At the peak learning rate of the original \Tf{} recipe, one AdamW step increases the held-out loss from 4.14 to 7.44.
Reducing the learning-rate multiplier of the new parameters from 20 to 4 limits this increase to 4.49, and with the smaller multiplier \Tfp{}-T reaches 72.06\% after ten epochs of fine-tuning; the main experiments keep the multiplier of \Tf{} for both initializations.
All runs here use FP32 with KD.
Along the linear path~\cite{frankle2020lmc,neyshabur2020transferred} from the calibrated model to its one-epoch solutions, measured at 11 points by dev1000 top-1 and teacher--student KL, the loss shows no barrier.
The largest eigenvalues are estimated by 12 power iterations with exact Hessian--vector products on one fixed batch of 2{,}048 augmented training images in FP32.

\begin{table}[H]
\small
\centering
\caption{Largest Hessian eigenvalues of the fine-tuning loss at initialization, estimated separately for the inherited and newly introduced parameters of \Tf{}-T.}
\label{tab:hessian}
\begin{tabular}{lcc}
\toprule
Initialization & Inherited parameters & New parameters \\
\midrule
Random & $2.1\times10^{3}$ & 3.5 \\
\rowcolor{oursbg}\ETf{} & $8.5\times10^{4}$ & $2.8\times10^{4}$ \\
\bottomrule
\end{tabular}
\end{table}

\section{Architecture Evaluation and Search}
\label{app:arch}
\subsection{Evaluation Protocol}
We use zero-epoch ImageNet validation accuracy to rank the existing \Tf{} variants, whose design tables report top-1, and held-out teacher--student KL divergence to screen new architectures.
Both use a short calibration of 3{,}000 steps per layer on 1{,}024 images (\cref{tab:score_proto}).
New candidates are selected by held-out KL rather than validation accuracy.

\begin{table}[H]
\small
\centering
\caption{Short calibration configuration for architecture evaluation on \Tf{}-T and \Tfp{}-T.}
\label{tab:score_proto}
\begin{tabular}{lc}
\toprule
Setting & Value \\
\midrule
Calibration / held-out images & 1{,}024 / 1{,}024 \\
Steps per layer & 3{,}000 \\
Fitted parameters & new parameters, inherited projections \\
Time per candidate & 178\,s, one A100 \\
Ranking known designs & zero-epoch top-1 \\
Screening new candidates & held-out KL \\
\bottomrule
\end{tabular}
\end{table}

\subsection{Ranking Existing Architectures}
All 16 variants of the three design tables of \Tf{}, including the SwiGLU inner model, IN keys and DWC on $Q$ and $K$, are implemented on the official \Tf{} code and evaluated after the short calibration.
The zero-epoch ranking agrees with the 30-epoch ranking most closely for the inner-model variants and less closely for key normalization (\cref{tab:repro_inner,tab:repro_norm,tab:repro_loc}).
Across the four comparisons, Kendall's $\tau$ is 0.87, 1.00, 0.60 and 0.87, with one-sided permutation $p$-values of 0.008, 0.001, 0.068 and 0.008, and the highest-ranked variant is always the design chosen by \Tf{}.
Without calibration, every TTT variant reaches 0.33 to 0.35\%.
Evaluating one candidate takes 178\,s on one A100 GPU, against 10.0 GPU-hours for one 30-epoch run.

\begin{table}[H]
\small
\centering
\caption{Ranking TTT inner models with and without updating the inherited parameters. For \Tf{} (30 ep), the columns are the frozen and fine-tuned settings reported by \Tf{}~\cite{t5paper}; for \ETf{} (0 ep), the frozen setting calibrates only the new parameters and the trainable setting also calibrates the inherited projections.}
\label{tab:repro_inner}
\vskip -0.1in

{%
\begin{tabular}{lccccc}
\toprule
 & & \multicolumn{2}{c}{Inherited weights frozen} & \multicolumn{2}{c}{Inherited weights trainable} \\
\cmidrule(lr){3-4}\cmidrule(lr){5-6}
Model & New Params & \Tf{} (30 ep) & \ETf{} (0 ep) & \Tf{} (30 ep) & \ETf{} (0 ep) \\
\midrule
\rowcolor{teacherbg}Softmax (teacher) & -- & 72.05 & -- & -- & -- \\
\midrule
Linear Attn & 0 & 3.71 & 3.71 & 63.30 & 12.20 \\
Linear + Proj$_{QK}$ & 0.3M & 24.39 & 30.31 & 66.23 & 48.37 \\
\midrule
TTT-1Layer-Gate & 0.3M & 61.95 & 28.68 & 67.59 & 58.20 \\
TTT-2Layer & 0.3M & 65.98 & 59.11 & 68.14 & 62.67 \\
TTT-3Layer & 0.5M & 67.09 & 61.58 & 68.93 & 64.18 \\
TTT-SwiGLU & 0.5M & 67.33 & 62.61 & 69.25 & 65.77 \\
\midrule
\multicolumn{2}{l}{Kendall $\tau$} & \multicolumn{2}{c}{0.87} & \multicolumn{2}{c}{1.00} \\
\bottomrule
\end{tabular}}

\vskip -0.15in
\end{table}

\begin{table}[H]
\small
\begin{minipage}[t]{0.47\textwidth}
\centering
\caption{Ranking key normalization variants by zero-epoch and 30-epoch accuracy. Stable marks whether 30-epoch fine-tuning is stable in \Tf{}.}
\label{tab:repro_norm}
\vskip -0.1in

{%
\resizebox{\linewidth}{!}{%
\begin{tabular}{lccc}
\toprule
Normalization & Stable & \Tf{} (30 ep) & \ETf{} (0 ep) \\
\midrule
None & \xmark & 0.37 & 67.85 \\
RMSNorm & \xmark & 57.38 & 67.83 \\
LayerNorm & \xmark & 57.25 & 67.94 \\
InstanceNorm & \cmark & 71.19 & 68.34 \\
IN w/o division by std & \cmark & 71.15 & 68.24 \\
IN w/o mean subtraction & \xmark & 51.43 & 67.76 \\
\multicolumn{2}{l}{Kendall $\tau$} & \multicolumn{2}{c}{0.60} \\
\bottomrule
\end{tabular}}}

\vskip -0.15in
\end{minipage}\hfill
\begin{minipage}[t]{0.47\textwidth}
\centering
\caption{Effect of locality modules on TTT architecture ranking. CPE is conditional positional encoding, DWC depth-wise convolution and NAT neighborhood attention.}
\label{tab:repro_loc}
\vskip -0.1in

\setlength{\tabcolsep}{4pt}
\begin{tabular}{lccc}
\toprule
Locality & MACs & \Tf{} (30 ep) & \ETf{} (0 ep) \\
\midrule
TTT (no locality) & 1.34G & 69.25 & 65.77 \\
+ CPE$(x)$ & 1.34G & 69.64 & 66.76 \\
+ DWC$(v)$ & 1.34G & 70.47 & 66.18 \\
+ DWC$_{QK}$ & 1.34G & 71.19 & 68.34 \\
+ DWC$_{QK}$ + NAT3 & 1.36G & 71.67 & 69.75 \\
+ DWC$_{QK}$ + NAT5 & 1.39G & 72.06 & 70.76 \\
\multicolumn{2}{l}{Kendall $\tau$} & \multicolumn{2}{c}{0.87} \\
\bottomrule
\end{tabular}

\vskip -0.2in
\end{minipage}
\end{table}

\subsection{Screening New Architectures}
\label{app:search}
Giga multiply--accumulate operations (GMACs) in this subsection are counted with our counter, matrix multiplications and convolutions plus neighborhood attention added analytically, which gives 1.338\,G for \Tf{}-T and 1.360\,G for \Tfp{}-T; \cref{tab:cls} uses the values reported by \Tf{} (1.34\,G and 1.39\,G).
With $\Delta\mathrm{KL}=\mathrm{KL}_{\mathrm{reference}}-\mathrm{KL}_{\mathrm{candidate}}$, we retain candidates with $\Delta\mathrm{KL}\ge2\delta=0.0073$ that increase GMACs by no more than 3\%, where $\delta=0.00365$ is the largest absolute KL difference between the first and the two other random draws of the new parameters of the baseline (three draws in total).
Round 1 screens single changes of \Tf{}-T and \Tfp{}-T; round 2 adopts a combination only if it improves on its best component by $2\delta$ (\cref{tab:search}).
We take \Tf{}-T with LePE7 forward to the fine-tuning experiment.

\paragraph{Validation by fine-tuning.}
To test whether the screening predicts fine-tuned accuracy, we fine-tune twelve \Tf{}-T candidates of \cref{tab:search} for 5 epochs with the FP16 KD recipe of \cref{tab:cls}, after calibration on 8{,}192 images (\cref{tab:search_ft}).
The candidates were fixed before fine-tuning, three each from the high, middle and low KL range, plus three candidates fine-tuned earlier.
Two candidates, the MSE inner loss and two inner steps, stop with non-finite losses in FP16 and are excluded.
Over the remaining ten, the Kendall rank correlation between held-out KL and 5-epoch top-1 is $\tau=0.82$, against $0.49$ for GMACs, and the candidate with the lowest KL is also the most accurate after fine-tuning.

\begin{table}[H]
\small
\centering
\caption{Held-out KL of the short calibration and ImageNet top-1 after 5 epochs of fine-tuning for \Tf{}-T candidates.}
\label{tab:search_ft}
\begin{tabular}{lccc}
\toprule
Change & GMACs & Held-out KL$\downarrow$ & 5-epoch top-1 \\
\midrule
inner width $2d$ & 1.598 & 0.1226 & \textbf{71.56} \\
DWC on $Q,K,V$ + LePE7 & 1.364 & 0.1317 & 71.46 \\
\rowcolor{oursbg}LePE7 & 1.360 & 0.1332 & \underline{71.49} \\
LePE3 & 1.342 & 0.1407 & 71.37 \\
output gate & 1.424 & 0.1449 & 71.36 \\
DWC on $Q,K,V$ & 1.342 & 0.1520 & 71.19 \\
$5\times5$ DWC & 1.352 & 0.1555 & 71.11 \\
baseline & 1.338 & 0.1613 & 71.12 \\
inner width by depth & 1.370 & 0.1810 & 71.16 \\
IN on $Q$ & 1.338 & 0.1915 & 71.10 \\
\bottomrule
\end{tabular}
\end{table}

\begin{table}[H]
\small
\centering
\caption{Screening of TTT architecture variants using short \ETf{} calibration. Candidates are evaluated by held-out KL and GMACs. The minimum KL reduction is 0.0073, with a maximum additional cost of 3\%.}
\label{tab:search}
\begin{tabular}{lllcccc}
\toprule
Round & Base & Change & GMACs & Held-out KL$\downarrow$ & Top-1 (\%) & Decision \\
\midrule
1 & \Tf{} & baseline & 1.338 & 0.1613 & 68.34 & Baseline \\
1 & \Tf{} & DWC on $Q,K,V$ & 1.342 & 0.1520 & 68.51 & Selected \\
1 & \Tf{} & $5\times5$ DWC & 1.352 & 0.1555 & 68.38 & Insufficient gain \\
1 & \Tf{} & MSE inner loss & 1.367 & 0.1563 & 68.48 & Insufficient gain \\
1 & \Tf{} & learnable inner step $\eta$ & 1.338 & 0.1566 & 68.39 & Insufficient gain \\
1 & \Tf{} & IN on $Q$ & 1.338 & 0.1915 & 67.67 & Higher KL \\
1 & \Tf{} & output gate & 1.424 & 0.1449 & 68.78 & Over budget \\
1 & \Tf{} & inner width $2d$ & 1.598 & 0.1226 & 69.16 & Over budget \\
1 & \Tf{} & two inner steps & 1.511 & 0.1916 & 67.74 & Higher KL \\
2 & \Tf{} & LePE3 & 1.342 & 0.1407 & 68.87 & Selected \\
2 & \Tf{} & LePE7 & 1.360 & 0.1332 & 69.00 & Selected \\
2 & \Tf{} & inner width by depth & 1.370 & 0.1810 & 67.72 & Higher KL \\
2 & \Tf{} & DWC on $Q,K,V$ + LePE7 & 1.364 & 0.1317 & 69.13 & Insufficient additional gain \\
\midrule
1 & \Tfp{} & baseline & 1.360 & 0.0739 & 70.76 & Baseline \\
1 & \Tfp{} & per-token output gate & 1.362 & 0.0631 & 70.87 & Selected \\
1 & \Tfp{} & NAT7 instead of NAT5 & 1.382 & 0.0552 & 71.27 & Selected \\
1 & \Tfp{} & static output gate & 1.360 & 0.0714 & 70.71 & Insufficient gain \\
1 & \Tfp{} & static gate, per channel & 1.360 & 0.0715 & 70.78 & Insufficient gain \\
1 & \Tfp{} & learnable inner step $\eta$ & 1.360 & 0.0729 & 70.76 & Insufficient gain \\
1 & \Tfp{} & DWC on $Q,K,V$ & 1.364 & 0.0729 & 70.77 & Insufficient gain \\
1 & \Tfp{} & MSE inner loss & 1.389 & 0.0747 & 70.76 & Insufficient gain \\
1 & \Tfp{} & IN on $Q$ & 1.360 & 0.0868 & 70.45 & Higher KL \\
1 & \Tfp{} & per-token gate, per channel & 1.447 & 0.0627 & 70.97 & Over budget \\
1 & \Tfp{} & NAT3 + per-token gate & 1.347 & 0.0919 & 70.09 & Higher KL \\
\bottomrule
\end{tabular}
\end{table}

\subsection{Locality Analysis and LePE}
\label{app:lepe7}
We analyze the contribution of nearby tokens to the teacher's attention output on 512 images.
We split the teacher output of each layer into five components $Y_b$ by the distance band of the keys, with $Y=\sum_bY_b$, and define the share of band $b$ as $\|Y_b\|_F^2/\sum_{b'}\|Y_{b'}\|_F^2$, pooled over images, tokens and channels.
To measure how much of each band a calibrated layer fails to reconstruct, we regress its residual $R=Y-\hat Y$ on the bands, $-R\approx\sum_b c_bY_b$, by least squares; $c_b$ is the missing fraction of band $b$.
Both quantities are averaged over the 12 layers.
The $3\times3$ neighborhood carries 36\% of the output energy, and its missing fraction is 0.66 for linear attention, 0.22 for TTT without locality modules, 0.17 for \Tf{}-T and 0.04 for \Tfp{}-T, the same order as the locality table of \Tf{}.
The reconstruction error of the local component thus decreases as explicit locality modules are introduced.
This motivates a zero-initialized $7\times7$ depth-wise convolution on the values, a locally enhanced positional encoding (LePE7)~\cite{cswin}, which lowers the held-out KL of \Tf{}-T by 17\% at 1.7\% extra MACs in the screening of \cref{app:search}.
\label{app:arch_ft}Fine-tuned for 5 epochs with the FP16 KD recipe of \cref{tab:cls}, \Tf{}-T + LePE7 reaches 71.49\% with seed 0, above the 71.19\% of the 30-epoch \Tf{}-T (\cref{tab:lepe7}).

\end{document}